%% file: main.tex
\documentclass[preprint,12pt]{elsarticle}
\usepackage[a4paper,margin=27mm]{geometry}
\usepackage{amsmath}
\usepackage[T1]{fontenc}
\usepackage{newtxtext}
\usepackage{newtxmath}

\usepackage{graphicx,booktabs,array,multirow}
\usepackage{caption}
\usepackage{microtype}
\usepackage{placeins}
\usepackage{xcolor,etoolbox}
\definecolor{ManuscriptLink}{HTML}{176DA1}
\usepackage[unicode,colorlinks=true,linkcolor=ManuscriptLink,citecolor=ManuscriptLink,urlcolor=ManuscriptLink]{hyperref}
\DeclareUrlCommand\path{\urlstyle{same}}
\newcommand{\manuscriptref}[2]{\mbox{\hyperref[#1]{#2}}}
\newcommand{\namedref}[2]{\manuscriptref{#2}{#1~\ref*{#2}}}
\makeatletter
\newcommand{\manuscriptpagenumber}{\normalfont\fontsize{11}{13}\selectfont\thepage}
\def\ps@plain{%
  \let\@oddhead\@empty\let\@evenhead\@empty
  \def\@oddfoot{\hfil\manuscriptpagenumber\hfil}%
  \let\@evenfoot\@oddfoot}
\AddToHook{begindocument/end}{%
  \hypersetup{linkcolor=ManuscriptLink,citecolor=ManuscriptLink,urlcolor=ManuscriptLink}%
  \pretocmd{\@cite}{\color{ManuscriptLink}}{}{\PackageWarning{manuscript}{Citation punctuation could not be styled}}}
\renewcommand{\emailauthor}[2]{\stepcounter{ead}%
  \g@addto@macro\@elseads{\raggedright\let\corref\@gobble
    \eadsep{\href{mailto:#1}{\nolinkurl{#1}}}\space(#2)%
    \def\eadsep{\unskip,\space}}}
\makeatother
\biboptions{numbers,sort&compress}

\journal{Advanced Engineering Informatics}
\date{November 19, 2026}
\hypersetup{pdftitle={PAIG-Net: A Physics-Audited Interpretable Graph Neural Network for Spatiotemporal Thermomechanical Field Prediction in LPBF-Related Laser Scanning},pdfauthor={Chang Sun, Hou Yi Chia, Daijun Hu, Wentao Yan}}

\begin{document}
\begin{frontmatter}
\title{{\fontsize{15}{18}\selectfont\bfseries
PAIG-Net: A Physics-Audited Interpretable Graph Neural Network\\
for Spatiotemporal Thermomechanical Field Prediction\\
in LPBF-Related Laser Scanning}}
\author[nus]{Chang Sun}
\author[nus]{Hou Yi Chia}
\author[imperial]{Daijun Hu}
\author[nus]{Wentao Yan\corref{corresponding}}
\ead{mpeyanw@nus.edu.sg}
\cortext[corresponding]{Corresponding author.}
\affiliation[nus]{organization={Department of Mechanical Engineering, National University of Singapore},
                  country={Singapore}}
\affiliation[imperial]{organization={Department of Mechanical Engineering, Imperial College London},
                       country={UK}}

\begin{abstract}
Artificial intelligence for smart manufacturing requires accurate and efficient process prediction, yet predictive accuracy alone does not establish which physical information is represented and used within neural surrogates. For laser scanning associated with laser powder bed fusion (LPBF), coordinated spatiotemporal thermomechanical field prediction and interpretation of learned physical representations remain challenging. In this work, a Physics-Audited Interpretable Graph Neural Network (PAIG-Net) is proposed to integrate physics-structured multi-field prediction with physically grounded interpretation of internal computation. By combining multiscale graph processing, time-dependent conditioning, thermal–mechanical coupling and deterministic constitutive closure, PAIG-Net predicts temperature rise, strain and stress fields at arbitrary query times without autoregressive rollout. Evaluation against finite-element simulations of multi-track laser scanning on bare 304 stainless steel substrates demonstrates high predictive accuracy across different process and geometric configurations, including when the model is queried directly at intermediate times not used for training supervision. Beyond predictive performance, a hierarchical physics-audit strategy combines input attribution, physical-state readouts, controlled internal interventions and representation exchanges to examine the organization and functional roles of physical information within the network. The audit distinguishes the accessibility of physical information from its functional use and reveals how the physical structure of predicted quantities is reflected in internal response transmission. These findings show that the roles of learned physical representations depend on their organization within the network and vary across predicted responses and process stages. These results establish a physically grounded approach to investigating the internal computation of GNN-based surrogates, extending their evaluation beyond predictive accuracy.
\end{abstract}
\end{frontmatter}
\clearpage

\input{body}
\clearpage
\section*{Declaration of Generative AI and AI-assisted technologies in the manuscript preparation process}

During the preparation of this work the authors used ChatGPT and Claude to assist with coding, language
editing and checking grammar and journal-format compliance. After using these tools, the authors
reviewed and edited the content as needed and take full responsibility for the content of the published
article.

\bibliographystyle{elsarticle-num}
\begingroup

\renewcommand{\bibfont}{\normalfont\normalsize}
\setlength{\bibsep}{2pt}
\bibliography{references}
\endgroup
\clearpage
\input{backmatter}
\end{document}

%% file: body.tex
\section{Introduction}
\label{sec:1}

Artificial intelligence for smart manufacturing requires accurate and efficient process prediction, yet
predictive accuracy alone does not establish which physical information is represented and used within
neural surrogates. Laser powder bed fusion (LPBF) is a metal additive manufacturing (AM) process
characterized by highly localized laser energy input, prescribed scanning paths and rapid thermal cycling
\cite{ref001}. For LPBF-related laser scanning, coordinated spatiotemporal thermomechanical field
prediction and causal interpretation of learned physical representations remain challenging
\cite{ref002}.

The highly transient and spatially heterogeneous thermomechanical response of LPBF is difficult to
characterize comprehensively. Therefore, numerical simulations are widely used to resolve the evolution
of temperature, strain and stress fields under prescribed process and geometric conditions
\cite{ref003,ref004,ref005,ref006}. However, their computational cost remains a significant barrier to
rapid process evaluation and design-space exploration \cite{ref007}. This motivates the development of
computationally efficient surrogate models that approximate the solver mapping from prescribed inputs to
thermomechanical fields while reliably reproducing the key process responses \cite{ref008,ref009}.

Benefiting from their ability to approximate nonlinear, high-dimensional mappings and provide rapid
inference, deep neural networks have increasingly been investigated as surrogate models for LPBF process
prediction \cite{ref010}. Existing research has widely explored specific process responses, such as
thermal histories, melt-pool descriptors, deformation, and stress fields \cite{ref011,ref012,ref013}.
However, the moving heat source, repeated thermal cycling, and nonlinear material behavior in LPBF can
produce strongly coupled and spatially heterogeneous thermomechanical responses \cite{ref014}, making it
challenging to consistently predict multiple spatially resolved thermal and mechanical states across
varying process and geometric conditions. Apart from field coverage, surrogate-based process analysis
also requires accurate predictions at requested physical times, including times not used for training
supervision \cite{ref015,ref016}. These spatial and temporal requirements complicate the development of
integrated surrogate models for process-level thermomechanical analysis.

Beyond predictive accuracy and spatiotemporal field coverage, the use of neural surrogates for
manufacturing process analysis also raises questions about physical consistency and transparency.
Incorporating physical knowledge through loss functions, constraints, or structured architectures is a
common strategy for promoting physical consistency and improving predictive reliability
\cite{ref017,ref018}. However, satisfying a prescribed physical relation does not necessarily demonstrate
that the corresponding physical information is encoded within the learned representations. Even when such
information can be recovered, this alone does not establish whether the network actually uses it to
generate predictions \cite{ref019,ref020}.

Explainable artificial intelligence provides tools for examining model behavior and improving
transparency \cite{ref021}. In LPBF and related AM applications, attribution-based analyses have been
used to identify influential inputs, regions, and features \cite{ref022,ref023}. Such attribution
analyses reveal model sensitivities but still have limitations in establishing which physically
meaningful states are represented internally and how these states are used during prediction
\cite{ref024,ref025}. Recent advances in interventional and causal analysis provide additional tools for
investigating these internal computational roles \cite{ref026}. However, applying these tools to LPBF
thermomechanical prediction requires more than identifying influential latent components. Thermal and
mechanical states are spatially distributed and history-dependent \cite{ref027}, while process changes
can alter both the fields and their spatiotemporal correspondence. Internal effects must therefore be
interpreted against explicitly defined physical descriptors and controlled process comparisons
\cite{ref028}, while distinguishing learned contributions from relations enforced by model architecture.
Consequently, a significant gap remains between demonstrating physically plausible predictions and
establishing whether and how physically meaningful internal representations causally influence those
predictions.

To address the challenges of coordinated spatiotemporal thermomechanical prediction and causal
interpretation of learned physical representations, this work proposes PAIG-Net, a Physics-Audited
Interpretable Graph Neural Network (GNN) for LPBF-related laser scanning. The network integrates learned
thermal and mechanical state representations and supports random-access field prediction conditioned on
arbitrary query time and process context, without requiring predictions at preceding time steps. Stress
is reconstructed from the predicted elastic strain using a prescribed constitutive relation. On this
basis, a hierarchical physics-audit strategy combines input attribution, physical-state readouts,
controlled internal interventions and representation exchanges to examine which physical information can
be recovered from learned representations, whether and how these representations causally influence
predictions, and how they contribute to model responses under prescribed process changes. The main
contributions of this work include:

(1) A physics-structured multi-field graph neural network architecture. This work develops a graph neural
surrogate that integrates learned thermal and mechanical state representations, deterministic
constitutive closure and direct conditioning on physical query time and process context, providing a
coordinated framework for spatiotemporal thermomechanical field prediction at arbitrary query times while
maintaining consistency of the mechanical relation by construction.

(2) A hierarchical physics-audit strategy for interpreting GNN-based physical surrogates. By combining
input attribution, physical-state readouts, controlled internal interventions and representation
exchanges, the proposed strategy progressively examines input importance, the accessibility of physical
information in learned representations, and the nature and magnitude of its causal influence on model
predictions.

(3) Empirical findings on physical-state representations and their functional roles. The proposed audit
reveals linearly accessible thermal-history and plastic-state information without recurrent updates,
functional roles that vary with network location, predicted response and process stage, and
tensor-associated stress-response transmission through distinct computational pathways.

Together, these contributions connect coordinated spatiotemporal thermomechanical field prediction with
the causal interpretation of learned physical representations. The resulting analyses provide insights
into how physical-state information is organized, used and transmitted within PAIG-Net, extending the
evaluation of GNN-based surrogates beyond predictive accuracy.

The remainder of this work is organized as follows. \namedref{Section}{sec:2} reviews related work on neural
surrogate modeling, physics-informed learning and explainable AI in manufacturing. \namedref{Section}{sec:3}
presents the PAIG-Net architecture, training strategy and hierarchical physics-audit methodology.
\namedref{Section}{sec:4} introduces the laser-scanning case study and discusses predictive performance,
temporal generalization and the physical interpretation of internal computation. Finally,
\namedref{Section}{sec:5} summarizes the main conclusions.

\section{Related work}
\label{sec:2}

The computational cost of resolving coupled thermal and mechanical fields in LPBF has motivated the
development of more efficient approaches to process prediction \cite{ref003,ref007}. Surrogate modeling
based on deep neural networks has addressed thermal fields, melt-pool characteristics, and mechanical
responses at different spatial scales in AM, particularly LPBF. These prediction tasks range from local
laser--material interactions and single-track responses to multi-track thermal evolution and part-scale
mechanical behavior. For thermal prediction, deep neural networks have been applied to predict transient
temperature distributions, cooling rates, thermal histories under different scanning conditions, and
melt-pool geometric descriptors from process parameters and temporal information \cite{ref011,ref029}.
Beyond thermal prediction, deep learning has also been explored for mechanical responses in additive
manufacturing, including deformation, distortion, residual stress, and selected stress or strain
quantities \cite{ref012,ref013,ref030,ref031}.

Among these deep-learning approaches, graph neural networks (GNNs) have been investigated for
geometry-aware and spatially resolved field prediction in computational mechanics and AM. Mesh-based
simulation domains can be represented as graphs, with nodes carrying local geometric and physical
information and edges describing spatial connectivity \cite{ref032}. Through message passing, GNNs
exchange information among neighboring nodes and incorporate local spatial interactions into field
prediction \cite{ref033,ref034}. In AM, graph-based approaches have been applied to thermal-field
evolution \cite{ref010,ref035} and thermomechanical distortion prediction \cite{ref036} across different
geometries and simulation domains. These studies demonstrate the potential of graph-based learning to
incorporate mesh connectivity and geometric structure into neural surrogate models for manufacturing
process prediction.

Despite these advances, using neural surrogates as integrated alternatives to LPBF thermomechanical
simulation remains challenging, as existing models differ in both the information required for prediction
and the physical responses they cover. Some formulations use available physical fields or intermediate
state variables as prediction inputs, whereas others directly map prescribed process conditions to
selected thermal or mechanical responses. When the required state inputs must first be obtained from
simulation, or when the outputs cover only part of the required thermomechanical response, additional
numerical calculations or separate models may still be needed to complete the prediction workflow.
Consequently, systematic studies of LPBF surrogates that directly predict coordinated, spatially resolved
temperature, total, plastic and elastic strain, and stress fields from prescribed process and geometric
conditions remain comparatively limited \cite{ref037,ref038,ref039}.

In addition to field coverage, temporal formulations range from sequential state prediction to direct
evaluation conditioned on physical time and process context \cite{ref008,ref015,ref016}. Their different
inference requirements, together with prediction accuracy at unsupervised times, also affect the use of
neural surrogates as alternatives to transient simulation. Therefore, temporal generalization and the
organization of inference are important considerations alongside field coverage when evaluating neural
surrogates for simulation replacement.

Beyond reproducing the required fields and their temporal evolution, using neural surrogates in place of
numerical simulation also requires evidence supporting the physical plausibility and consistency of
predictions. Physical knowledge has usually been incorporated through physics-informed loss functions,
physical constraints, and structured network architectures to promote physically plausible behavior
\cite{ref017,ref040,ref041}. Loss-based approaches encourage predictions to satisfy prescribed physical
relations during training, whereas physical relations embedded directly in the forward computation can
enforce specific dependencies by construction \cite{ref018}. In AM thermomechanical modeling, such
strategies have been explored to constrain thermal evolution and mechanical responses using governing
equations and known state relations \cite{ref009,ref038}. The resulting models are commonly evaluated
through prediction errors, physical residuals, and the satisfaction of imposed relations, providing
evidence of predictive accuracy and output-level physical consistency \cite{ref042}. However, physical
consistency of the outputs and physical interpretation of internal computation are related but distinct
aspects of surrogate assessment \cite{ref019}. Such evaluations have limitations in revealing which
physically meaningful states are represented within the learned network and how those representations are
used during prediction.

To examine model behavior and improve the transparency of neural predictions, explainable artificial
intelligence tools have been increasingly applied \cite{ref021}. Attribution methods and response-curve
analyses, including SHAP, gradient-based attribution, and accumulated local effects (ALE), have been used
to characterize the dependence of model outputs on selected inputs or internal features
\cite{ref043,ref044,ref045}. In AM and LPBF applications, such analyses have been used to investigate the
influence of process parameters, geometric characteristics, sensing features, and spatial regions on
predicted responses \cite{ref022,ref023}. They provide useful descriptions of model sensitivity and can
reveal changes in influential factors across process conditions or stages. Despite this, conventional
importance rankings and physically plausible response trends do not directly identify the physical states
encoded within the network or establish their causal roles in generating predictions.

To investigate these internal computational roles, internal-representation analysis and controlled
interventions have also been explored in neural networks in recent years \cite{ref020,ref024}. More
specifically, diagnostic readouts examine whether predefined concepts or physical quantities can be
recovered from network activations, while interventional studies assess how modifying, blocking, or
exchanging selected representations changes model predictions \cite{ref025,ref026}. These approaches
distinguish recoverable information from information that affects prediction and allow the roles of
intermediate computational pathways to be examined. However, internal perturbation is not automatically
equivalent to a realizable change in the physical process \cite{ref028}. For LPBF thermomechanical
prediction, the interpretation of such effects depends on explicitly defined physical states,
solver-evaluated process responses, and meaningful spatial and temporal comparisons between
configurations.

In summary, existing research has made significant progress in neural prediction of AM process responses,
physics-informed modeling, and attribution analysis of model behavior. However, there are still
challenges in developing integrated neural alternatives to LPBF thermomechanical simulation. For
predictive capability, these challenges concern the coordinated prediction of multiple spatially resolved
physical states from prescribed process and geometric conditions, together with temporal generalization
and flexible inference at requested physical times. For physical plausibility and interpretability, the
challenges concern both the consistency of surrogate predictions with physical knowledge and the
transparency of the internal computations that generate them. In particular, predictive agreement and
satisfaction of imposed physical relations provide limited insight into how learned representations are
organized and used during inference, and further evidence is needed to establish the physical meaning and
causal roles of internal representations.

\section{Methodology}
\label{sec:3}

\subsection{Methodological overview}
\label{sec:3.1}

To address the challenges of coordinated multi-field prediction and physically grounded interpretation of
model-internal computation, this work proposes PAIG-Net, a Physics-Audited Interpretable Graph Neural
Network (GNN) for LPBF thermomechanical field prediction. The proposed methodology combines
physics-structured multi-field prediction with a hierarchical physics-audit strategy for LPBF. PAIG-Net
predicts temperature-rise, strain and stress fields under prescribed process and geometric conditions and
scanning schedules, allowing direct evaluation at arbitrary query times without autoregressive rollout.
The prediction network couples learned thermal and mechanical representations and reconstructs stress
from the predicted elastic strain through the prescribed constitutive relation. Solver-generated fields
provide supervision and reference data for evaluation. After training, input attribution, physical-state
readouts, controlled internal interventions and representation exchanges are applied with the network
parameters fixed to examine input dependence, physical-state encoding, functional effects and
contributions to process-induced responses. Physical descriptors and paired solver responses provide
references for interpreting these model-internal effects. This methodology connects spatiotemporal field
prediction with physically grounded interpretation of how physical information is organized and used
within the network.

\subsection{Physics-Audited Interpretable Graph Neural Network}
\label{sec:3.2}

To coordinate thermal and mechanical field prediction, PAIG-Net adopts two coupled graph-network
pathways, as shown in \namedref{Fig.}{fig:1}. For each physical query time, mesh-based node and edge features
and the corresponding time-dependent nodal features are encoded and processed within the two pathways.
Both pathways follow the same multiscale graph-processing scheme with independent parameters, combining
local spatial interactions with information aggregated over coarser regions. Global process and geometric
descriptors condition the intermediate feature updates. The thermal pathway predicts nodal temperature
rise and supplies learned thermal representations and temperature predictions to the mechanical pathway
through the coupling module. The mechanical pathway combines its own encoded information with these
thermal inputs to predict total logarithmic, plastic and elastic strain tensors. The stress tensor is
then reconstructed from the predicted elastic strain through the prescribed constitutive relation, from
which von Mises stress is evaluated.

\begin{figure}[htbp]
\centering
\includegraphics[width=\linewidth,height=0.72\textheight,keepaspectratio]{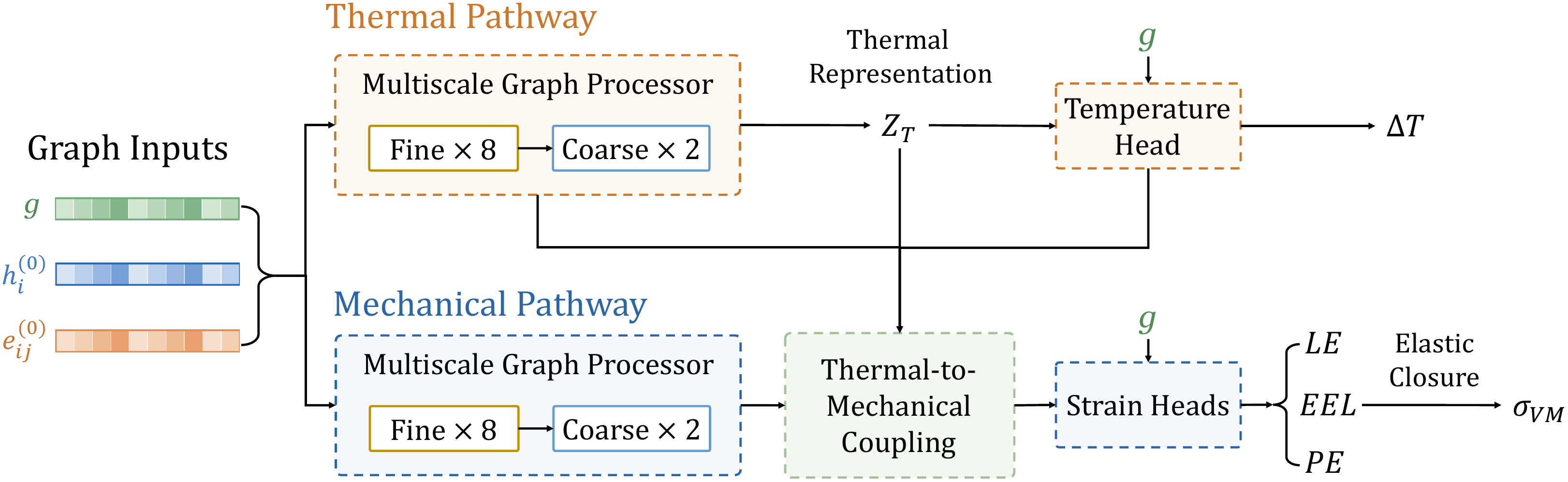}
\caption{Overall architecture of PAIG-Net.}
\label{fig:1}
\end{figure}

\subsubsection{Graph representation and time-conditioned inputs}
\label{sec:3.2.1}

To represent the spatially distributed thermal and mechanical fields, each LPBF configuration is
described by a graph constructed from the finite-element mesh, as shown in \namedref{Fig.}{fig:2}. Graph nodes
correspond to mesh nodes, while edges describe their local spatial connectivity. In the local graph,
\(i\) denotes the receiving node, while \(j\) represents one of its neighboring nodes connected through a
directed edge. Local input features and predicted field values are associated with the corresponding
nodes, providing a common spatial basis for field prediction and comparison with the reference solutions.

\begin{figure}[htbp]
\centering
\includegraphics[width=.81\linewidth]{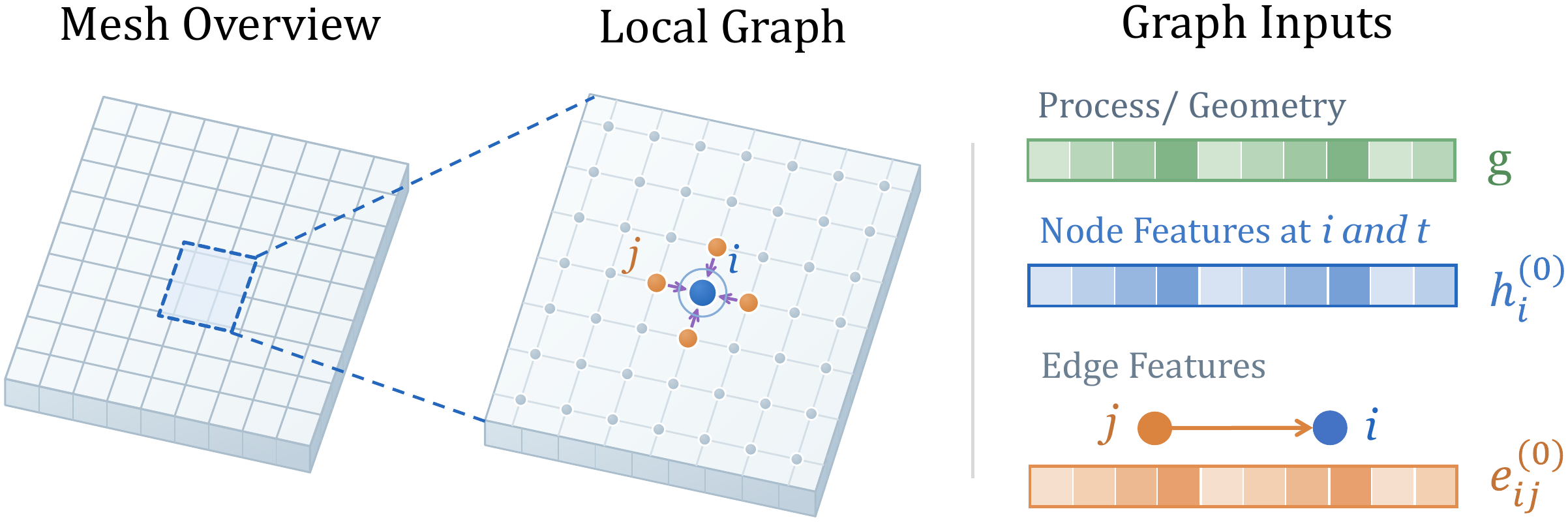}
\caption{Graph representation and input features of PAIG-Net.}
\label{fig:2}
\end{figure}

The input information is organized at the graph, node and edge levels. Global process and geometric
conditions are represented by a descriptor vector, \(g\), which includes laser power, scanning speed,
hatch spacing and geometric dimensions. Within each graph, static node features at node \(i\) describe
local geometry and boundary conditions through normalized coordinates, a top-surface indicator and
boundary-condition information. Edge attributes associated with the directed edge from \(j\) to \(i\)
describe the spatial relations between connected nodes. These inputs specify both the overall
configuration and the local spatial conditions within the computational domain.

In addition to these spatial and process descriptors, the input representation must specify the scanning
conditions at an arbitrary physical query time \(t\) within the simulated process duration. For each node
\(i\), the prescribed scan path and its timing are used to construct time-dependent nodal features at
\(t\), describing laser activity, the position of the node relative to the laser, exposure status and the
elapsed time since exposure. This construction relates the requested physical time to the scanning
conditions at individual nodes, allowing the network to evaluate the corresponding fields without
requiring predictions from preceding time steps.

The static and time-dependent nodal features are concatenated and mapped to latent node representations
by a node encoder, while an edge encoder maps the edge attributes to latent edge representations. These
encoded features are supplied to the multiscale graph processor for information exchange between
connected nodes. The global descriptors also condition the intermediate node-feature updates during graph
processing.

\subsubsection{Multiscale graph processing}
\label{sec:3.2.2}

To capture spatial interactions at different scales, PAIG-Net employs a multiscale graph processor that
combines fine-graph message passing with information exchange over a coarser graph, as shown in
\namedref{Fig.}{fig:3}. Following the node and edge encoders, the resulting latent features are processed
through eight fine-graph message blocks (GMBs), which update the node and edge representations based on
the local mesh connectivity. These operations enable the exchange of information among neighboring nodes
while retaining the spatial resolution of the original graph.

\begin{figure}[htbp]
\centering
\includegraphics[width=\linewidth,height=0.72\textheight,keepaspectratio]{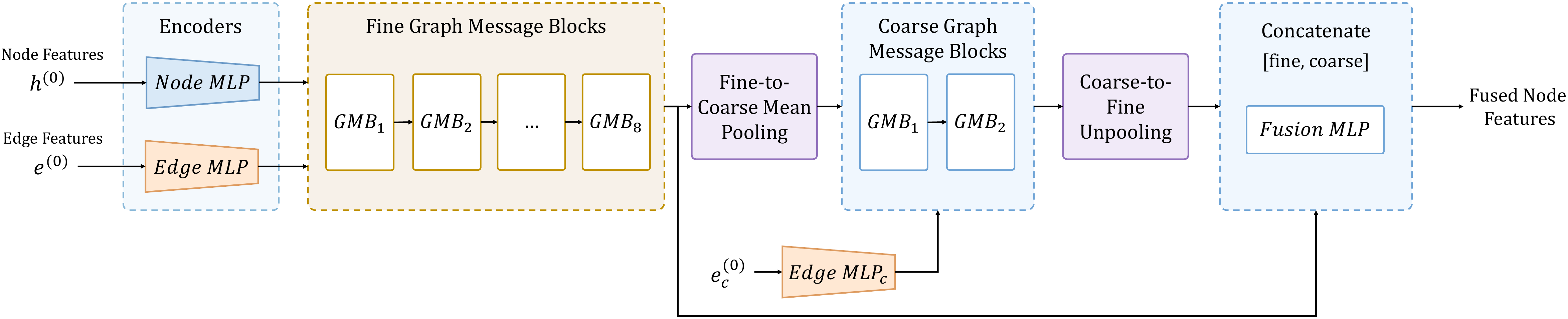}
\caption{Multiscale graph processing architecture of PAIG-Net.}
\label{fig:3}
\end{figure}

To incorporate information over larger spatial regions, the fine-graph node representations are
subsequently aggregated onto a coarse graph through mean pooling. Each coarse node receives the average
representation of the fine nodes assigned to it, while the corresponding coarse-edge attributes are
independently encoded by an edge MLP. Two additional GMBs then perform message passing over the coarse
graph, allowing information to propagate through a reduced spatial representation. The resulting
coarse-node features are mapped back to their corresponding fine nodes through coarse-to-fine unpooling.

The recovered coarse features are concatenated with the fine-graph representations retained before
pooling, and a fusion MLP combines the two sets of features into the final node representations. This
design integrates local spatial information with features propagated over coarser regions, while
preserving node-level outputs on the original mesh. Both thermal and mechanical pathways employ the same
multiscale processing scheme with independent network parameters. The node and edge updates within each
GMB, together with their conditioning by global process and geometric information, are described in the
following subsection.

\subsubsection{Graph message blocks with process-conditioned updates}
\label{sec:3.2.3}

\begin{figure}[htbp]
\centering
\includegraphics[width=\linewidth,height=0.72\textheight,keepaspectratio]{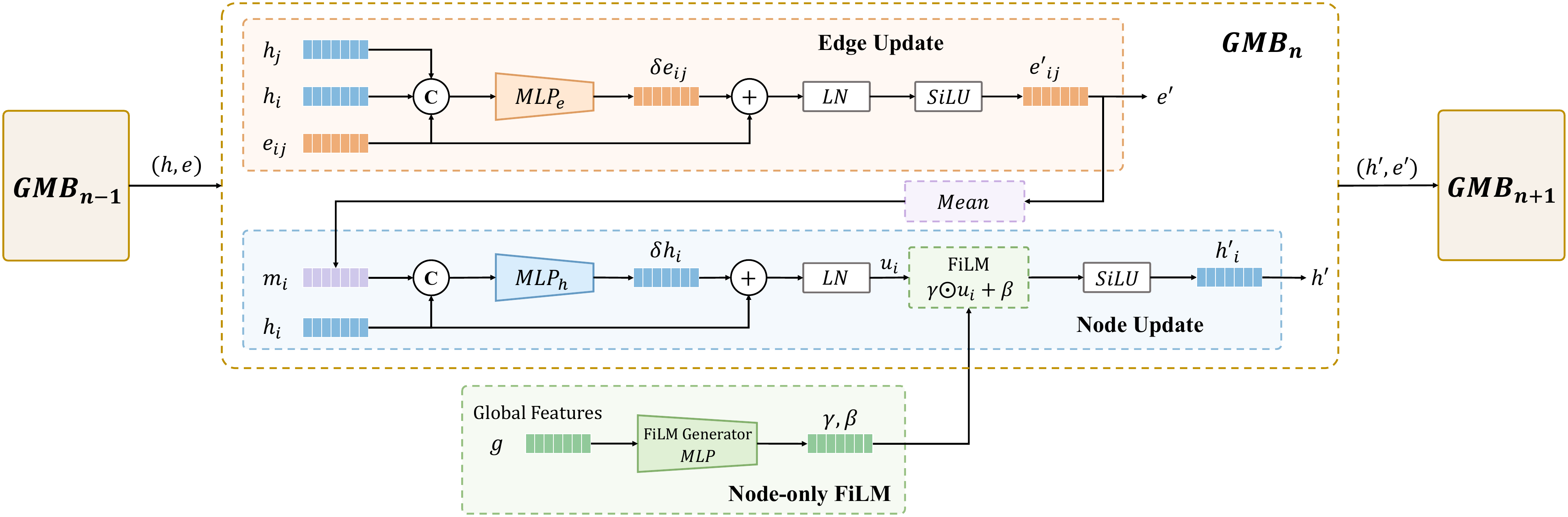}
\caption{Edge and node updates with node-only FiLM conditioning in PAIG-Net.}
\label{fig:4}
\end{figure}

Within the multiscale graph processor, spatial information is exchanged through graph message blocks
(GMBs), each consisting of sequential edge and node updates, as illustrated in \namedref{Fig.}{fig:4}. For a
directed edge from node \(j\) to node \(i\), the corresponding representations of the sending node,
\(\mathbf{h}_{j}\), the receiving node, \(\mathbf{h}_{i}\), and the edge, \(\mathbf{e}_{ij}\), are
concatenated and processed by an edge MLP to obtain an incremental edge update. This increment is added
to the original edge representation, followed by layer normalization and SiLU activation. The updated
edge representation is expressed as

\begin{gather}
\Delta\mathbf{e}_{ij} = \mathrm{MLP}_{e}(\left\lbrack \mathbf{h}_{j},\ \mathbf{h}_{i},\mathbf{e}_{ij} \right\rbrack) \label{eq:1} \\
{\mathbf{e}'}_{ij} = \mathrm{SiLU}(\mathrm{LN}(\mathbf{e}_{ij} + \Delta\mathbf{e}_{ij})) \label{eq:2}
\end{gather}

where \(\mathrm{LN}\) denotes layer normalization. For each receiving node \(i\), the updated
representations of its incoming edges are then aggregated through mean pooling to obtain the neighborhood
message,

\begin{equation}
\mathbf{m}_{i} = \frac{1}{\left| \mathcal{N}(i) \right|}\sum_{j \in \mathcal{N}(i)}{\mathbf{e}'}_{ij}
\label{eq:3}
\end{equation}

where \(\mathcal{N}(i)\) denotes the set of neighboring nodes connected to node \(i\) through incoming
edges.

The aggregated message \(\mathbf{m}_{i}\) is subsequently concatenated with the current node
representation \(\mathbf{h}_{i}\) and processed by a node MLP. Similar to the edge update, a residual
connection and layer normalization are applied to obtain the intermediate node representation
\(\mathbf{u}_{i}\). To incorporate the prescribed process and geometric conditions, a feature-wise linear
modulation (FiLM) mechanism generates scaling and shifting parameters from the global descriptor vector
\(\mathbf{g}\). Each GMB employs an independent FiLM generator, with its scaling parameterized around
unity. The node update is expressed as

\begin{gather}
\Delta\mathbf{h}_{i} = \mathrm{MLP}_{h}\left( \left\lbrack \mathbf{h}_{i},\mathbf{m}_{i} \right\rbrack \right) \label{eq:4} \\[3pt]
\mathbf{u}_{i} = \mathrm{LN}\left( \mathbf{h}_{i} + \Delta\mathbf{h}_{i} \right) \label{eq:5} \\[3pt]
\left\lbrack {\tilde{\gamma}}^{(\ell)},\beta^{(\ell)} \right\rbrack = \mathrm{MLP}_{\mathrm{FiLM}}^{(\ell)}\left( \mathbf{g} \right) \label{eq:6} \\[3pt]
\gamma^{(\ell)} = 1 + s_{\mathrm{FiLM}}{\tilde{\gamma}}^{(\ell)} \label{eq:7} \\[3pt]
\mathbf{h'}_{i} = \mathrm{SiLU}\left( \gamma^{\left( \ell \right)}\odot\mathbf{u}_{i} + \beta^{(\ell)} \right) \label{eq:8}
\end{gather}

where \(\odot\) denotes element-wise multiplication, and \(s_{\mathrm{FiLM}}\) is a fixed scaling factor
controlling the magnitude of the multiplicative modulation. FiLM is applied only to the node update,
allowing the global process and geometric descriptors to modulate the local information aggregated
through message passing. The updated node and edge representations are passed to subsequent GMBs, with
the same computational structure employed in both fine and coarse graph processing.

\subsubsection{Thermomechanical coupling and field prediction}
\label{sec:3.2.4}

Following multiscale graph processing, the thermal pathway maps the fused node features to learned
thermal representations, which are combined with the global process and geometric descriptors for
temperature prediction. The temperature head produces a standardized output, which is converted using the
thermal pathway normalization statistics to obtain the nodal temperature rise \(\widehat{\Delta T_{i}}\)
in physical units. Both the learned thermal representations and the predicted temperature rise are
subsequently supplied to the mechanical pathway, providing complementary information for mechanical-state
prediction.

The mechanical pathway independently processes the graph inputs through the multiscale architecture
described in \namedref{Section}{sec:3.2.2}, producing its own fused node features. Thermal information is then
incorporated through a coupling module that combines node-level thermal representations, predicted
temperature rise and graph-level thermal information. The first two inputs are mapped to the mechanical
feature space through separate learned affine projections, providing node-specific additive
contributions. For graph-level conditioning, the fused thermal features are averaged over all nodes and
mapped through a learned affine transformation to generate channel-wise scaling and shifting parameters.
These parameters modulate the fused mechanical features through a FiLM-type operation, expressed as

\begin{gather}
{\overline{\mathbf{f}}}^{\mathrm{T}} = \frac{1}{N}\sum_{i = 1}^{N}\mathbf{f}_{i}^{\mathrm{T}} \label{eq:9} \\
\left\lbrack \gamma_{\mathrm{T}},\ \beta_{\mathrm{T}} \right\rbrack = \mathcal{L}_{\mathrm{T}}({\overline{\mathbf{f}}}^{\mathrm{T}}) \label{eq:10} \\
{\tilde{\mathbf{f}}}_{i}^{M} = \left( 1 + \gamma_{\mathrm{T}} \right)\odot\mathbf{f}_{i}^{M} + \beta_{\mathrm{T}} + \mathcal{L}_{z}\left( \mathbf{z}_{i}^{\mathrm{T}} \right) + \mathcal{L}_{\Delta\mathrm{T}}({\widehat{\Delta T_{i}}}^{*}) \label{eq:11}
\end{gather}

where \(\mathbf{f}_{i}^{T}\) and \(\mathbf{f}_{i}^{M}\) denote the fused thermal and mechanical node
features, respectively, \(\mathbf{z}_{i}^{\mathrm{T}}\) is the learned thermal representation, and
\(\mathcal{L}_{\mathrm{T}}\), \(\mathcal{L}_{z}\) and \(\mathcal{L}_{\Delta\mathrm{T}}\) denote learned
affine mappings. \({\widehat{\Delta T_{i}}}^{*} = (\widehat{\Delta T_{i}} -
\mu_{\Delta\mathrm{T}}^{M})/\sigma_{\Delta\mathrm{T}}^{M}\), where \(\mu_{\Delta\mathrm{T}}^{M}\) and
\(\sigma_{\Delta\mathrm{T}}^{M}\) are the temperature-rise normalization statistics used by the
mechanical pathway. The graph-level modulation parameters are shared across nodes and applied once after
mechanical multiscale fusion. Unlike the FiLM conditioning within GMBs, this modulation is generated from
learned thermal features rather than the global input descriptors.

The thermally conditioned node features are subsequently mapped to a shared mechanical representation and
combined with the global descriptors for field prediction. Three separate prediction heads produce the
six independent components of the total logarithmic-strain, plastic-strain and elastic-strain tensors at
each node. Their standardized outputs are converted into physical strain components using the
corresponding normalization statistics. The total equivalent strain is then evaluated from the predicted
total logarithmic-strain tensor. In this formulation, the strain tensors are learned prediction targets,
while the subsequent stress calculation follows an explicitly prescribed constitutive relation.

The stress tensor is calculated from the predicted elastic-strain tensor using the prescribed isotropic
elastic constitutive relation,

\begin{equation}
{\hat{\boldsymbol{\sigma}}}_{i} = 2G{\hat{\varepsilon}}_{i}^{e} + \lambda\operatorname{tr}({\hat{\varepsilon}}_{i}^{e})\mathbf{I}
\label{eq:12}
\end{equation}

where \({\hat{\varepsilon}}_{i}^{e}\) is the predicted elastic-strain tensor in physical units, \(G\) and
\(\lambda\) are the shear modulus and first Lamé parameter, respectively, and \(\mathbf{I}\) is the
second-order identity tensor. The elastic constants follow the material definition adopted in the
reference simulations, and the calculation uses the prescribed tensor-shear convention. The von Mises
stress is subsequently evaluated as

\begin{gather}
{\hat{\sigma}}_{\mathrm{VM},i} = \sqrt{\frac{3}{2}{\hat{s}}_{i}:{\hat{s}}_{i}} \label{eq:13} \\
{\hat{s}}_{i} = {\hat{\sigma}}_{i} - \frac{1}{3}\operatorname{tr}({\hat{\sigma}}_{i})\mathbf{I} \label{eq:14}
\end{gather}

The stress and von Mises calculations are applied to the de-standardized elastic-strain predictions as
fixed, differentiable operations within the training objective and during evaluation. Consequently,
stress-related errors propagate through the constitutive relation to the elastic-strain prediction
pathway and its upstream trainable components.

\subsubsection{Staged training and multi-field supervision}
\label{sec:3.2.5}

In this work, PAIG-Net adopts a staged training procedure to coordinate thermal and mechanical field
learning. The thermal pathway is first trained independently using solver-generated temperature-rise
fields at the prescribed supervision times. Its parameters are subsequently frozen, while its temperature
predictions and learned thermal representations are supplied to the mechanical pathway at each query
time. During the second stage, the mechanical pathway and the coupling module are optimized jointly using
the corresponding strain and stress fields. This arrangement retains the trained thermal predictor while
allowing the mechanical pathway to learn how to incorporate thermal information into mechanical-state
prediction.

The mechanical training objective combines component-wise supervision of the predicted total
logarithmic-strain, plastic-strain and elastic-strain tensors with supervision of the stress tensor and
von Mises stress obtained through the constitutive calculation described in \namedref{Section}{sec:3.2.4}.
These contributions are combined using fixed weighting coefficients:

\begin{equation}
\begin{gathered}
\mathcal{L}_{\mathrm{mech}} = \omega_{\mathrm{LE}}\mathcal{L}_{\mathrm{LE}} + \omega_{\mathrm{PE}}\mathcal{L}_{\mathrm{PE}} + \omega_{\mathrm{EEL}}\mathcal{L}_{\mathrm{EEL}} + \omega_{\mathrm{S}}\mathcal{L}_{\mathrm{S}} \\
{}+ \omega_{\mathrm{VM,std}}\mathcal{L}_{\mathrm{VM,std}} + \omega_{\mathrm{VM,WAPE}}\mathcal{L}_{\mathrm{VM,WAPE}}
\end{gathered}
\label{eq:15}
\end{equation}

where \(\mathcal{L}_{\mathrm{LE}}\), \(\mathcal{L}_{\mathrm{PE}}\), and \(\mathcal{L}_{\mathrm{EEL}}\)
supervise the components of the respective strain tensors, while \(\mathcal{L}_{\mathrm{S}}\) supervises
the reconstructed stress tensor. The same von Mises prediction is supervised using two loss terms, with
\(\mathcal{L}_{\mathrm{VM,std}}\) measuring prediction errors on the standardized scale and
\(\mathcal{L}_{\mathrm{VM,WAPE}}\) evaluating errors using weighted absolute percentage error (WAPE). The
weighting coefficients remain fixed during mechanical training, with their numerical values and the
optimization settings specified in \namedref{Section}{sec:4.1.2}.

Through the prescribed constitutive relation, the stress-tensor and von Mises losses also provide
supervision to the elastic-strain prediction pathway. Their gradients propagate through the constitutive
calculation to the elastic-strain head and the upstream trainable components of the mechanical pathway
and coupling module, while the thermal pathway remains fixed. In this way, elastic-strain learning is
informed by both strain-level and stress-level objectives, alongside separate supervision of the total
and plastic strain fields.

\subsection{Hierarchical physics-audit strategy}
\label{sec:3.3}

The physics-structured architecture and training objectives described above incorporate physical
knowledge into field prediction, but do not establish how physically meaningful information is organized
and functionally used within the learned representations. To investigate these aspects, a hierarchical
physics-audit strategy is applied to the trained PAIG-Net while keeping the prediction network parameters
fixed. The analysis first characterizes input dependence through attribution and response analysis,
followed by diagnostic readouts that examine the accessibility of selected physical states within the
hidden representations. Controlled internal interventions and representation exchanges are subsequently
employed to examine the functional effects of these representations and their contributions to
process-induced model responses. Solver-derived physical quantities and controlled process comparisons
provide references for interpreting the internal computation.

\subsubsection{Input attribution and response analysis}
\label{sec:3.3.1}

Input attribution is first employed to examine how the prescribed process and geometric conditions
contribute to PAIG-Net predictions of temperature rise, equivalent strain and von Mises stress. For each
predicted quantity, the mean value within a selected spatial region is used as the scalar attribution
target. The signed contributions of global input descriptors are estimated using background-averaged
integrated gradients, which integrate the model gradients along interpolation paths between reference
configurations and the evaluated input. During this calculation, the graph structure, static node and
edge inputs, and time-dependent query features remain fixed to those of the evaluated configuration. In
addition to the signed contributions, the corresponding path-averaged gradients are used to characterize
the directions of model sensitivity.

For mechanical predictions, the global descriptors influence the outputs both through the thermal pathway
and directly through the mechanical pathway. Their attributions are therefore decomposed according to the
corresponding computational routes. The relative contribution of the thermal route is quantified by its
share of the combined absolute attribution magnitudes from both routes, calculated for individual
descriptors or selected descriptor groups. This analysis allows the allocation of input contributions
between the thermal and mechanical pathways to be examined across different predicted quantities and
process stages.

To complement the attribution analysis, accumulated local effects (ALE) are also employed to characterize
how the predicted responses vary across the sampled parameter domain. For each selected process or
geometric parameter, its range is divided into intervals, and the prediction differences between the
interval endpoints are averaged over the configurations within each interval. These local effects are
subsequently accumulated and centered to obtain the ALE curves. Unlike the global attribution
calculation, the graph and query inputs are regenerated consistently with each modified parameter value,
allowing the resulting predictions to reflect the corresponding changes in the prescribed process and
geometric conditions.

\subsubsection{Physical-state encoding through diagnostic readouts}
\label{sec:3.3.2}

To examine the physical information represented within PAIG-Net, linear diagnostic readouts are fitted to
recover selected thermal and mechanical quantities from the learned node representations
\cite{ref020,ref046}. Although the physical meanings of individual hidden features are not known a
priori, successful linear recovery indicates that information about the selected physical quantity is
present in their combined representation and can be readily accessed without a complex nonlinear mapping.
Specifically, for a hidden representation \(\mathbf{h}_{i}\) at node \(i\), the corresponding physical
quantity is estimated as

\begin{equation}
{\hat{q}}_{i} = \mathbf{w}^{\mathrm{T}}\mathbf{h}_{i} + b
\label{eq:16}
\end{equation}

where \(\mathbf{w}\) and \(b\) are the fitted readout coefficients and intercept. Separate readouts are
fitted using ridge regression at selected network locations, while the parameters of PAIG-Net remain
fixed.

The physical targets are obtained from the reference simulation fields. For the thermal pathway, these
include the current temperature rise \(\theta\), the maximum recorded temperature rise up to the query
time \(H_{\max}\), its excess over the current value \(H_{\mathrm{ex}}\), and the accumulated positive
thermal exposure \(D\). The history-related quantities are constructed from the available thermal records
up to each query time. For the mechanical pathway, the selected targets include elastic-strain,
plastic-strain and stress measures, together with accumulated equivalent plastic strain (PEEQ). Readout
performance is evaluated on held-out process configurations to examine the linear accessibility of these
physical quantities at different network locations and process stages.

\subsubsection{Readout-guided internal interventions}
\label{sec:3.3.3}

Although diagnostic readouts establish the linear accessibility of physical information within the
learned representations, they do not determine whether the corresponding information influences model
predictions. To examine its functional role, controlled interventions are performed along directions
associated with the selected physical readouts. For a physical quantity \(q\), the intervention direction
is constructed from its fitted readout coefficients \(\mathbf{w}_{q}\) and the covariance matrix
\(\boldsymbol{\Sigma}\) of the hidden features. The covariance accounts for the scales and correlations
among these features, while the direction is normalized to produce a prescribed change in the target
readout. Specifically, the intervention is defined as

\begin{gather}
\mathbf{d}_{q} = \frac{\boldsymbol{\Sigma}\mathbf{w}_{q}}{\mathbf{w}_{q}^{\mathrm{T}}\boldsymbol{\Sigma}\mathbf{w}_{q}} \label{eq:17} \\
\mathbf{h}_{i}' = \mathbf{h}_{i} + \delta_{q}\mathbf{d}_{q} \label{eq:18}
\end{gather}

where \(\delta_{q}\) controls the magnitude and sign of the prescribed readout change. The modified
representation replaces the original features at the selected network location, and the downstream
computation is repeated while keeping the external inputs and network parameters fixed. The difference
between the modified and original predictions measures the causal effect of this specific internal
intervention on the model output.

Together with matched random controls and comparisons across physical readout directions, these
interventions examine whether the resulting functional effects are direction-specific or shared, and how
they vary across network locations, predicted fields and process stages.

\subsubsection{Paired representation exchanges}
\label{sec:3.3.4}

While readout-guided interventions examine the functional effects of modifying selected internal
representations, paired representation exchanges are employed to investigate how these representations
contribute to model responses induced by changes in process conditions. As illustrated in
\namedref{Fig.}{fig:5}, two configurations, A and B, are paired under a prescribed process change, with their
corresponding spatial locations and process stages aligned for comparison. At a selected network
location, the complete representation or a subspace associated with selected physical readouts is
exchanged between the two configurations. In \namedref{Fig.}{fig:5}, \(P\) denotes the projection onto the
exchanged subspace, and \(z^{\mathrm{rem}}\) denotes the retained component of the representation. The
receiving configuration retains its remaining internal information and external inputs, while the
downstream computation is repeated with the network parameters fixed. The exchanges are performed in both
directions, allowing the transmission and blocking of the original model response to be examined.
Corresponding finite-element responses provide physical references for these comparisons.

\begin{figure}[htbp]
\centering
\includegraphics[width=\linewidth,height=0.72\textheight,keepaspectratio]{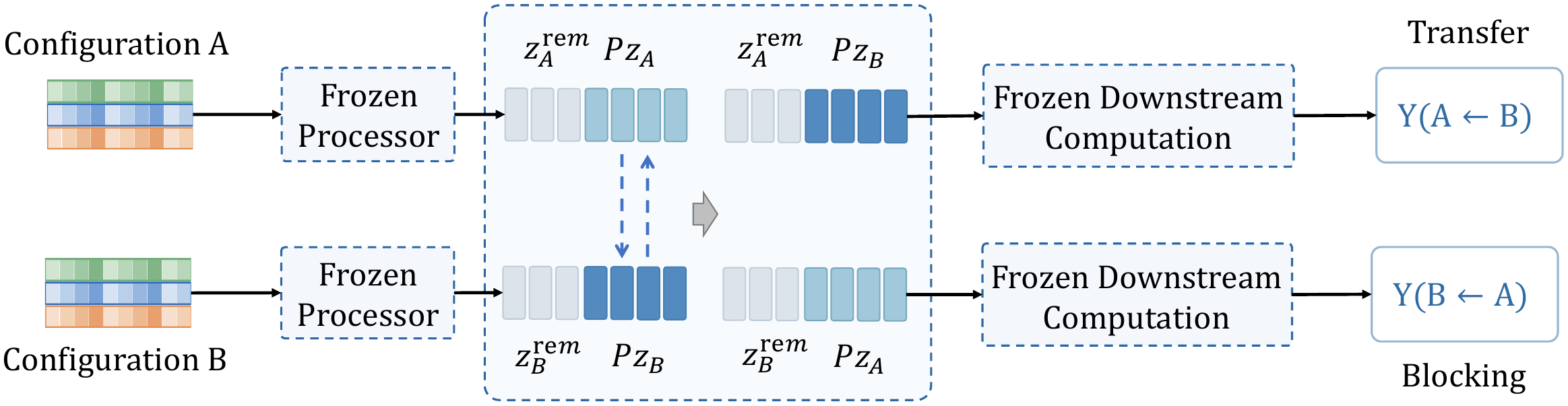}
\caption{Paired representation exchanges for evaluating the transfer and blocking of process-induced model responses.}
\label{fig:5}
\end{figure}

Let \({\hat{\mathbf{Y}}}_{A}\) and \({\hat{\mathbf{Y}}}_{B}\) denote the original predictions for the two
configurations, and \({\hat{\mathbf{Y}}}_{A \leftarrow B}\) and \({\hat{\mathbf{Y}}}_{B \leftarrow A}\)
denote the predictions after receiving the selected representation from the opposite configuration. The
original model response, transfer response and blocking response are defined as

\begin{gather}
\mathbf{r} = {\hat{\mathbf{Y}}}_{B} - {\hat{\mathbf{Y}}}_{A} \label{eq:19} \\
\mathbf{r}_{\mathrm{transfer}} = {\hat{\mathbf{Y}}}_{A \leftarrow B} - {\hat{\mathbf{Y}}}_{A} \label{eq:20} \\
\mathbf{r}_{\mathrm{block}} = {\hat{\mathbf{Y}}}_{B} - {\hat{\mathbf{Y}}}_{B \leftarrow A} \label{eq:21}
\end{gather}

where \(\mathbf{r}\) denotes the original model response to the prescribed process change. For responses
of sufficient magnitude, their alignment with the original model response is quantified through the
transfer and blocking coefficients,

\begin{gather}
a_{\mathrm{transfer}} = \frac{\left\langle \mathbf{r}_{\mathrm{transfer}},\mathbf{r} \right\rangle}{\left\langle \mathbf{r},\mathbf{r} \right\rangle} \label{eq:22} \\
a_{\mathrm{block}} = \frac{\left\langle \mathbf{r}_{\mathrm{block}},\mathbf{r} \right\rangle}{\left\langle \mathbf{r},\mathbf{r} \right\rangle} \label{eq:23}
\end{gather}

The inner products are evaluated over corresponding spatial nodes. These signed coefficients quantify the
components of the exchanged responses aligned with the original model response, while spatial cosine
similarity and response magnitude provide complementary measures of their spatial agreement. By comparing
complete representations with selected physical subspaces, such as those associated with tensor-valued
states, this analysis examines how physical information participates in the transmission of
process-induced responses.

In summary, these analyses connect input dependence and the accessibility of physical information within
PAIG-Net to the functional roles of learned representations in prediction. Controlled internal
interventions examine the causal effects of readout-associated modifications, while paired representation
exchanges investigate how selected internal information contributes to the transfer and blocking of model
responses to prescribed process changes. Corresponding finite-element responses provide physical
references for interpreting these model-internal effects.

\section{Case study and results}
\label{sec:4}

\subsection{Case study setup}
\label{sec:4.1}

\subsubsection{Numerical model and datasets}
\label{sec:4.1.1}

Laser scanning along individual tracks and arrays of adjacent tracks on bare metal plates is a common
method in additive manufacturing benchmark studies to characterize thermal responses under controlled
process conditions \cite{ref047,ref048,ref049}. To focus on the heating and cooling associated with laser
scanning and the resulting mechanical responses, this work selects laser scanning on a solid substrate as
the case study, in which the laser traverses a prescribed surface region along successive tracks without
powder deposition or layer addition.

The case study considers a rectangular 304 stainless steel substrate with a rectangular scanning region
on its upper surface. The process and geometric variables include laser power, scanning speed, hatch
spacing, substrate length, width and thickness, and the dimensions of the scanning region. All
configurations use the same scanning strategy, with the track layout and scanning duration determined by
the specified process and geometric parameters. Varying these parameters provides different spatial and
temporal patterns of heat input for examining the thermal and mechanical responses.

Accordingly, the thermomechanical responses are simulated in Abaqus using sequentially coupled thermal
and mechanical finite element analyses, following the modeling approach established in previous studies
of laser heating and the resulting mechanical responses in metal additive manufacturing
\cite{ref004,ref014,ref050}. The thermal analysis applies a moving heat source along the prescribed scan
path, accounting for temperature-dependent thermal conductivity and specific heat, together with
convective and radiative heat losses. The resulting temperature histories are subsequently applied as
thermal loading in an elastoplastic mechanical analysis incorporating thermal expansion and geometric
nonlinearity.

Specifically, the material model uses Young's modulus of 200 GPa, Poisson's ratio of 0.29, an initial
yield stress of 215 MPa and a thermal expansion coefficient of \(1.73 \times 10^{-5}\,\mathrm{K}^{-1}\).
Laser heating is represented by a moving uniform box with an absorption coefficient of 0.7. The substrate
is discretized using a structured hexahedral mesh, with DC3D8 elements used for the thermal analysis and
C3D8R elements for the mechanical analysis. To obtain a computationally tractable representation of the
scanning process, this work defines the heat-source dimensions and scan-track layout at effective scales
suited to the numerical resolution, drawing on previous studies of thermal scaling and effective
heat-input models \cite{ref049,ref051,ref052,ref053}. For the scale ratios adopted in the present
sampling design, the baseline parameter relations are

\[
v_{\mathrm{sim}} = \frac{v_{\mathrm{ref}}}{10},\ \ h_{\mathrm{sim,target}} = 12.5h_{\mathrm{ref}},\ \ P_{\mathrm{sim}} = P_{\mathrm{ref}}\frac{v_{\mathrm{sim}}}{v_{\mathrm{ref}}}\frac{h_{\mathrm{sim,used}}}{h_{\mathrm{ref}}}
\]

where the subscripts \(\mathrm{ref}\) and \(\mathrm{sim}\) denote the reference process scale and the
simulation scale, respectively. The factors 10 and 12.5 represent the adopted simulation-to-reference
ratios of effective source size and track-interaction width, respectively.

\namedref{Table}{tab:1} summarizes the nominal parameter ranges at the reference scale and their corresponding
values at the simulation scale. The ranges listed in the table define the nominal design domain at the
reference scale and the corresponding ranges at the simulation scale. Here, \(r_{L} =
L_{\mathrm{scan}}/L_{\mathrm{sub}}\) and \(r_{W} = W_{\mathrm{scan}}/W_{\mathrm{sub}}\), where the
subscripts ``scan'' and ``sub'' denote the scanning region and the substrate, respectively. The target
hatch spacing \(h_{\mathrm{sim,target}}\) is specified by the baseline mapping, while
\(h_{\mathrm{sim,used}}\) is the actual spacing which is obtained after an integer number of tracks is
arranged within the scanning region. Accordingly, the simulation power range represents nominal mapping,
while the power used for each mapped configuration is calculated from the actual spacing to preserve
\(P/(vh)\). To increase coverage near the domain boundaries, the lower and upper bounds of the reference
ranges are multiplied by 0.95 and 1.05, respectively. A Latin hypercube sampling design, supplemented by
broader sampling in the simulation parameter space and local perturbations, is used to generate a total
of 2,000 numerical configurations. The scanning-region dimensions are given by \(L_{\mathrm{scan}} =
r_{L}L_{\mathrm{sub}}\) and \(W_{\mathrm{scan}} = r_{W}W_{\mathrm{sub}}\), while \(h\) and
\(N_{\mathrm{trk}}\) denote the actual hatch spacing \(h_{\mathrm{sim,used}}\) and the resulting number
of scan tracks, respectively.

\input{tables/table01}

Temperature, total logarithmic strain (LE), plastic strain and stress fields are recorded at 20 selected
stages during scanning and subsequent cooling, together with their physical timestamps. The dataset is
divided by process configuration into training, validation and test subsets with 1600, 200 and 200
configurations, respectively, with all nodes and stages from each configuration retained in the same
subset. Ten stages are used for training supervision, while the remaining ten provide reference fields at
additional query times not used for supervision. Further simulation and preprocessing details are
available as described in the Data Availability.

\subsubsection{PAIG-Net implementation and training}
\label{sec:4.1.2}

Based on the dataset described above, PAIG-Net is implemented with a hidden feature dimension of 448 in
both the thermal and mechanical pathways. Each pathway employs eight fine-graph GMBs and two coarse-graph
GMBs, with independent parameters as described in \namedref{Section}{sec:3.2}. The FiLM scaling factor,
\(s_{\mathrm{FiLM}}\), is fixed at 0.1 for all GMBs. Following the staged training procedure described in
\namedref{Section}{sec:3.2.5}, the thermal pathway is kept fixed while the coupling module and mechanical
pathway are jointly optimized. The AdamW optimizer is employed with a constant learning rate of \(1
\times 10^{-5}\) and a weight decay of \(1 \times 10^{-4}\). Training is performed for 20 epochs, with
gradients accumulated over four iterations before each optimizer update and the gradient norm clipped to
1. The mechanical loss weights are fixed at
\(\omega_{\mathrm{LE}}\)=\(\omega_{\mathrm{PE}}\)=\(\omega_{\mathrm{S}}\)=0.5,
\(\omega_{\mathrm{EEL}}\)=1.0, and \(\omega_{\mathrm{VM,std}}\)=\(\omega_{\mathrm{VM,WAPE}}\)=0.1.

\subsubsection{Physics-audit settings}
\label{sec:4.1.3}

Following training, the physics audit is conducted with PAIG-Net in evaluation mode and its parameters
fixed. The analyses use configurations from the main dataset, additional simulations with more densely
recorded thermal histories, and paired configurations with prescribed changes in process conditions.

For input attribution, laser power, scanning speed, hatch spacing and selected geometric descriptors are
examined using regional mean predictions as scalar targets. Global attribution is evaluated using
background-averaged integrated gradients, with 64 training configurations examined at the mid-scan and
final stages and eight reference configurations per case. ALE is evaluated with the corresponding
parameter-dependent input features regenerated for each parameter change.

Linear diagnostic readouts are fitted using ridge regression with five-fold cross-validation grouped by
process configuration. Fitting uses records at supervised stages, while evaluation includes held-out
configurations and additional query times. Linear and small nonlinear models fitted directly to the
original inputs, together with controls using shuffled physical target trajectories, provide the
corresponding comparisons.

Readout-guided internal interventions use dose multipliers of \(\pm 0.25\), \(\pm 0.5\) and \(\pm 1\),
scaled by a reference readout level for the thermal analysis and by the target standard deviation for the
mechanical analysis. Matched random perturbations are evaluated at the positive 0.5 level. After that,
paired representation exchanges compare complete representations, selected physical-readout subspaces,
their remaining components and matched random subspaces. The configurations, stages and spatial regions
used for individual comparisons are described alongside the corresponding results, with additional
numerical settings provided in the Supplementary Material.

\subsection{Predictive performance}
\label{sec:4.2}

\subsubsection{Field accuracy across process configurations}
\label{sec:4.2.1}

The field prediction accuracy of PAIG-Net is evaluated for temperature rise, equivalent strain and von
Mises stress using the 200 process configurations in the test set. \namedref{Table}{tab:2} summarizes the
accuracy across 20 recorded stages throughout the simulated process and separately at the final recorded
stage. For each process configuration, WAPE is calculated as the ratio of the summed absolute prediction
errors to the summed absolute reference values over the evaluated nodes and times, expressed as a
percentage. The median WAPE across configurations and its 95\% bootstrap confidence interval are
reported. \(R^2\) and mean absolute error (MAE) are calculated from the predictions and reference values
pooled over the evaluated nodes, stages and configurations.

\input{tables/table02}

As shown in \namedref{Table}{tab:2}, the median WAPE values for temperature rise (\(\Delta T\)), equivalent
strain (\(\varepsilon_{\mathrm{eq}}\)) and von Mises stress (\(\sigma_{\mathrm{VM}}\)) at the final
recorded stage are 1.12\%, 5.94\% and 9.30\%, respectively. When evaluated across all 20 stages, the
corresponding values are 1.86\%, 6.26\% and 9.10\%. Together with the high \(R^2\) values, these results
demonstrate the ability of PAIG-Net to reproduce the overall thermal and mechanical field responses
across the evaluated process configurations and stages.

\begin{figure}[htbp]
\centering
\includegraphics[width=\linewidth,height=0.72\textheight,keepaspectratio]{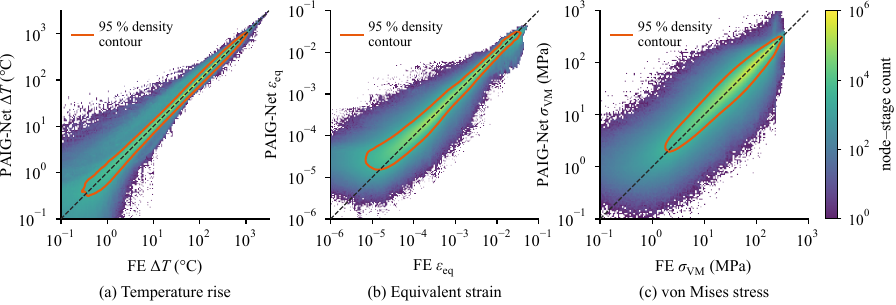}
\caption{Parity of PAIG-Net predictions and FE reference values across 20 recorded stages: (a) temperature rise, (b) equivalent strain and (c) von Mises stress.}
\label{fig:6}
\end{figure}

\begin{figure}[!t]
\centering
\includegraphics[width=\linewidth,height=0.72\textheight,keepaspectratio]{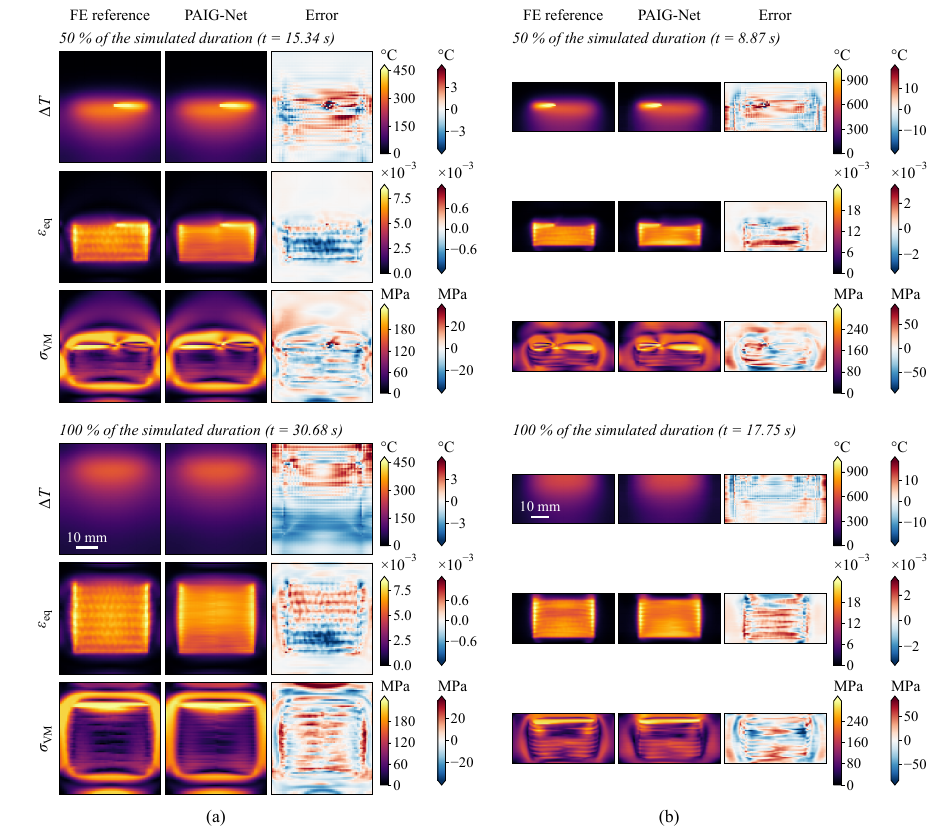}
\caption{Top-surface field comparisons at 50\% and 100\% of the simulated duration for (a) configuration 1 and (b) configuration 2. Error denotes the PAIG-Net prediction minus the corresponding FE reference value.}
\label{fig:7}
\end{figure}

To examine predictive accuracy within the nominal parameter domain, \namedref{Table}{tab:2} also reports
results for process configurations whose process and geometric parameters lie within the ranges specified
in \namedref{Table}{tab:1}. At the final recorded stage, the median WAPE values within these ranges are 1.01\%,
4.86\% and 8.30\% for temperature rise, equivalent strain and von Mises stress, respectively.

\namedref{Fig.}{fig:6} further compares PAIG-Net predictions with FE reference values across all 20 recorded
stages of the test configurations. For all three responses, the highest-density regions follow the
identity line over a broad range of field magnitudes, while relative deviations are more pronounced at
small response magnitudes.

To examine the spatial structure of the predicted fields and their errors, \namedref{Fig.}{fig:7} compares
the top-surface fields of two test configurations at 50\% and 100\% of the simulated duration. The
substrates in configurations 1 and 2 measure 45.5 \(\times\) 49.7 \(\times\) 0.738 mm and 59.0 \(\times\)
28.8 \(\times\) 0.536 mm, respectively, in width, length and thickness. In configuration 1, a 129.7 W laser
scans a 34.4 \(\times\) 31.8 mm region, whereas a 279.2 W laser scans a 35.7 \(\times\) 22.4
mm region in configuration 2. Over all nodes of the three-dimensional mesh and all 20 recorded stages, configuration 1 has
WAPEs of 1.87\%, 6.32\% and 8.70\% for temperature rise, equivalent strain and von Mises stress,
respectively. These correspond approximately to the 52nd, 52nd and 40th percentiles of their respective
error distributions in the test set. The corresponding WAPEs for configuration 2 are 2.55\%, 8.78\% and
16.77\%, approximately at the 88th, 83rd and 93rd percentiles.

For temperature rise, PAIG-Net captures the location and spatial extent of the heated region at both
stages, with only small deviations visible near the heat source and along the scan tracks. The equivalent
strain predictions reproduce the extent of the regions with elevated strain and their expansion between
the two stages, while some finer variations associated with individual scan tracks are smoother than in
the FE reference. The von Mises stress predictions reproduce the principal stress concentrations and the
high-stress band along the boundary of the scanned region, with only some discrepancies along individual
scan tracks and overprediction of some local stress peaks remaining.

In summary, even for configuration 2 with relatively high prediction errors within the test set, PAIG-Net
captures the main spatial patterns of all three FE reference fields at both stages.

\subsubsection{Prediction at additional physical times}
\label{sec:4.2.2}

The temporal prediction accuracy of PAIG-Net is further evaluated at times not used for training
supervision. The training supervision of PAIG-Net is provided at ten time fractions, corresponding to
10\%, 20\%, \ldots{}, 100\% of the simulated duration, and PAIG-Net is queried directly at the
intervening stored stages, corresponding to 15\%, 25\%, \ldots{}, 95\% of the simulated duration. For
comparison, its predictions at adjacent supervised fractions are interpolated linearly in time to
estimate the fields at the same intervening times. Both approaches are evaluated against the
corresponding FE reference fields. For the evaluated outputs between supervised fractions, the median
configuration WAPEs of direct PAIG-Net queries are 1.73\%, 6.08\% and 8.65\% for temperature rise,
equivalent strain and von Mises stress, respectively, compared with 7.11\%, 10.16\% and 18.92\% obtained
by linear interpolation. When WAPE is aggregated over these intervening stages, direct querying yields
lower errors than linear interpolation for every evaluated process configuration and each response.

\begin{figure}[htbp]
\centering
\includegraphics[width=\linewidth,height=0.72\textheight,keepaspectratio]{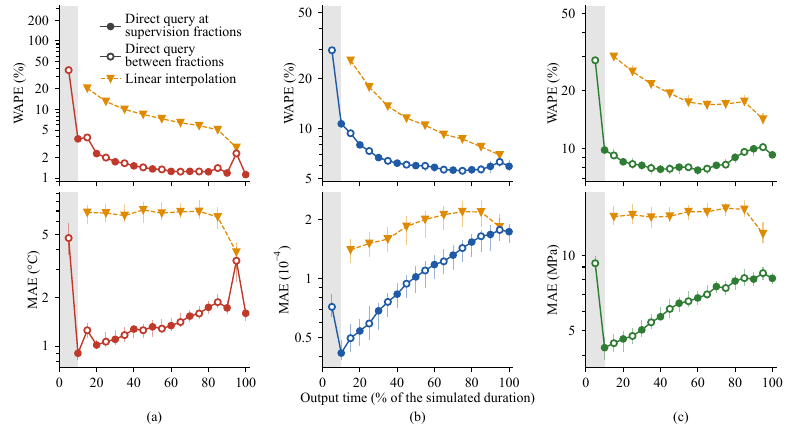}
\caption{Temporal prediction accuracy of PAIG-Net: (a) temperature rise, (b) equivalent strain and (c) von Mises stress.}
\label{fig:8}
\end{figure}

\namedref{Fig.}{fig:8} compares the prediction errors across the 20 recorded stages. The upper and lower rows
show the median configuration WAPE and MAE at each stage, respectively, with error bars indicating 95\%
bootstrap confidence intervals. The median configuration WAPEs aggregated over the supervision fractions
are 1.42\%, 6.07\% and 8.53\% for temperature rise, equivalent strain and von Mises stress, respectively.
Compared with these values, the errors at the intervening stages remain similar for equivalent strain and
von Mises stress, with a modest overall increase for temperature rise. The error profiles also follow
similar trends at the supervision fractions and intervening stages. These results indicate that PAIG-Net
retains comparable overall field prediction accuracy when queried at times between those used for
training supervision.

It should be noted that the stage at 5\% of the simulated duration precedes the earliest training
supervision fraction and exhibits higher relative errors for all three responses than those aggregated
over the intervening stages from 15\% to 95\%. The MAEs for temperature rise and von Mises stress are
also higher, whereas the MAE for equivalent strain remains comparable. For equivalent strain, this
combination of higher relative error and relatively small absolute error reflects the small reference
strain magnitudes at this early stage.

\namedref{Fig.}{fig:9} illustrates the evolution of the top-surface fields for configuration 1 from
\manuscriptref{fig:7}{Fig.~\ref*{fig:7}(a)}, at 5\%, 15\%, \ldots{}, 95\% of the simulated duration. None of
these time fractions are used for training supervision. As scanning proceeds, PAIG-Net follows the moving
heated region and the progressive expansion of the broader temperature distribution. The predicted
mechanical fields also develop with the scanned area, reproducing the growth of the region with elevated
strain and the evolution of the high-stress band along its boundary. For this configuration, the largest
relative errors among the displayed stages occur at the first two stages displayed. From 25\% to 95\% of
the simulated duration, the all-node WAPEs at the displayed stages range from 0.86\% to 3.80\% for
temperature rise, 5.37\% to 7.48\% for equivalent strain and 6.82\% to 12.62\% for von Mises stress.
Together with the temporal error comparisons in \namedref{Fig.}{fig:8}, these results show that PAIG-Net
reproduces the progression of the main thermal and mechanical field structures at the evaluated times
between the supervision fractions.

\begin{figure}[htbp]
\centering
\makebox[\linewidth][c]{\includegraphics[width=1.05\linewidth]{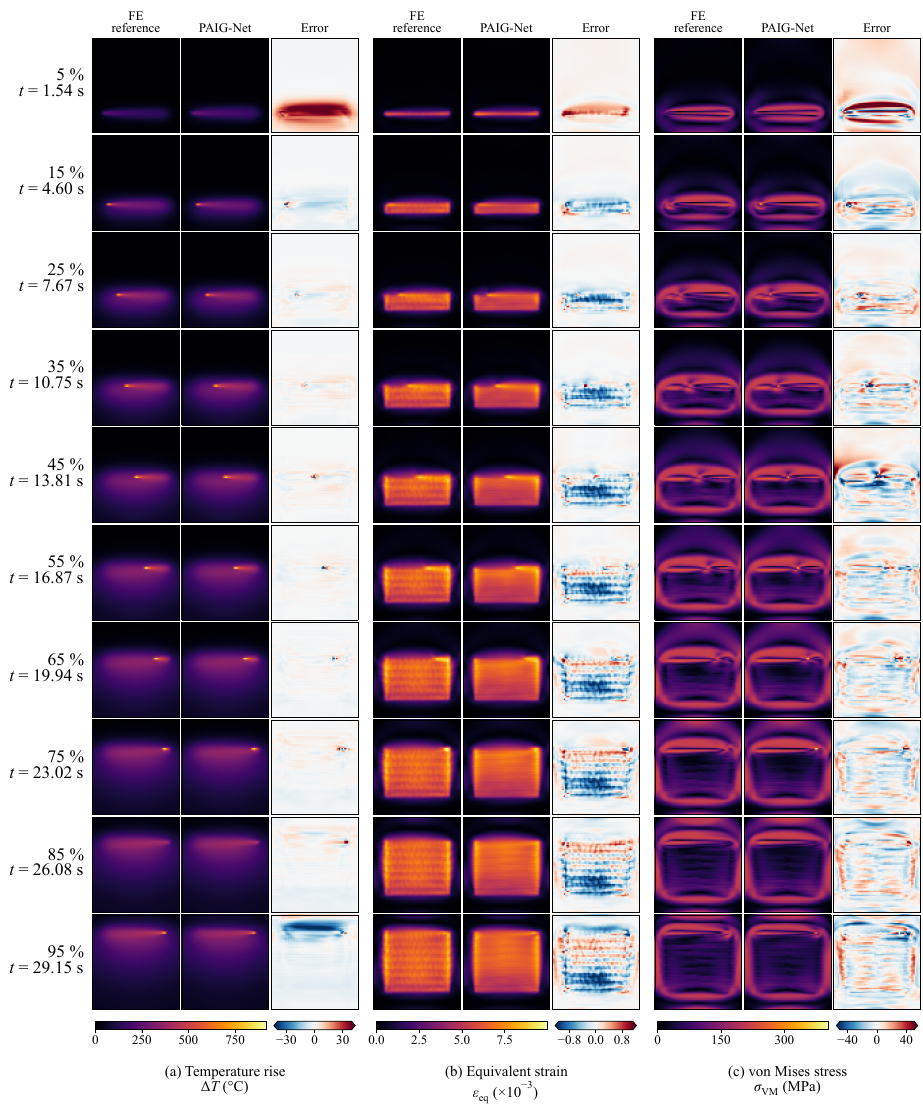}}
\caption{Evolution of the predicted and FE top-surface fields for configuration 1 at time fractions not used for training supervision: (a) temperature rise, (b) equivalent strain and (c) von Mises stress.}
\label{fig:9}
\end{figure}

On a single NVIDIA GeForce RTX 4060 (8 GB), a single PAIG-Net model evaluation for all three response
fields over all nodes takes a median of 0.66 s per test configuration, with a range of 0.28--1.27 s
across the evaluated graph sizes.

\FloatBarrier
\subsection{Physical interpretation and causal analysis}
\label{sec:4.3}

\FloatBarrier
\subsubsection{Input dependence of thermal and mechanical predictions}
\label{sec:4.3.1}

The prediction results presented above establish the accuracy of PAIG-Net in reproducing the
thermomechanical fields, but do not explain how the process and geometric conditions contribute to its
predictions. To investigate these relationships, the input dependencies of temperature rise, equivalent
strain and von Mises stress are first examined.

\medskip
\noindent\begin{minipage}{\linewidth}
\captionsetup{type=figure}
\centering
\includegraphics[width=.98\linewidth,height=0.72\textheight,keepaspectratio]{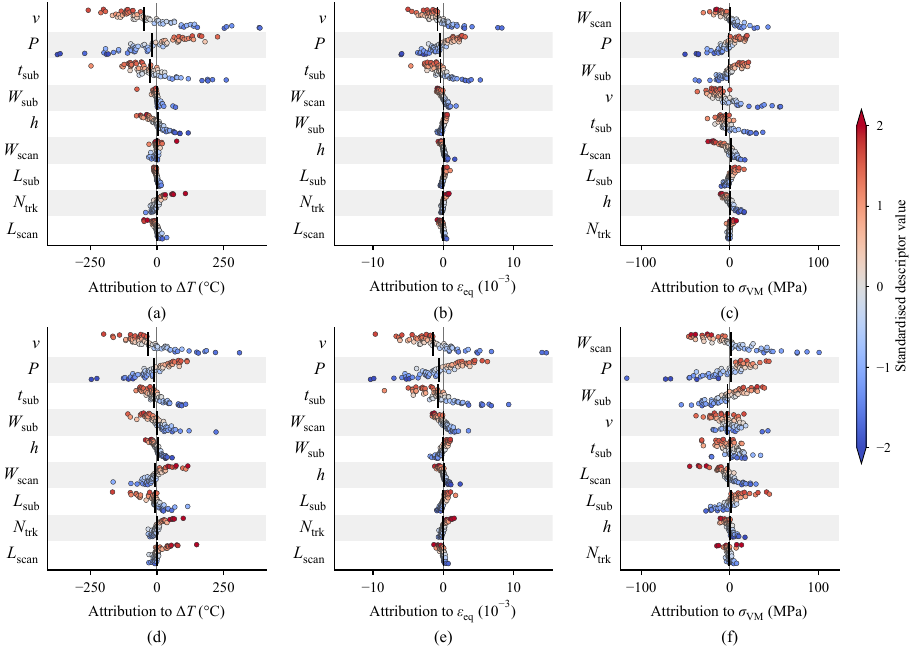}
\caption{Global input attribution of PAIG-Net predictions: (a--c) mid-scan and (d--f) final stage.}
\label{fig:10}
\end{minipage}\par
\smallskip
\noindent\begin{minipage}{\linewidth}
\captionsetup{type=figure}
\centering
\includegraphics[width=.98\linewidth,height=0.72\textheight,keepaspectratio]{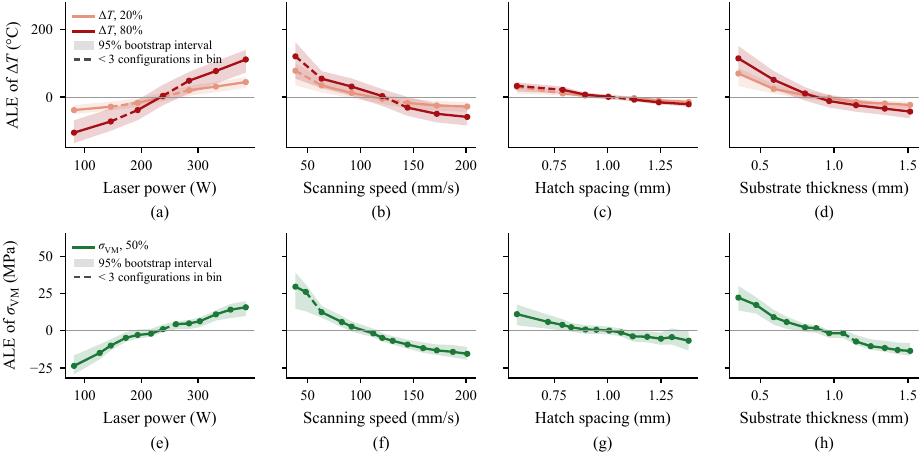}
\caption{Accumulated local effects of process and geometric parameters on PAIG-Net predictions: (a--d) temperature rise, (e--h) von Mises stress.}
\label{fig:11}
\end{minipage}\par

\namedref{Fig.}{fig:10} compares the contributions of nine
global input descriptors across 64 training configurations, with \namedref{Fig.}{fig:10} (a)--(c) showing
mid-scan and \namedref{Fig.}{fig:10} (d)--(f) showing the final stage. The attribution targets are the mean
temperature rise within 3 mm of the laser position and the mean equivalent strain and von Mises stress
over the scan area. Background-averaged integrated gradients are used to estimate signed contributions
relative to the reference configurations, while the corresponding path-averaged gradients characterize
the directions of model sensitivity along the attribution paths. Each marker represents one
configuration. Within each descriptor row, markers are arranged vertically from higher descriptor values
in red to lower values in blue, while their horizontal positions indicate signed contributions.

For the evaluated configurations, the near-laser temperature-rise prediction exhibits positive
sensitivities to laser power and the number of scan tracks, and negative sensitivities to scanning speed,
hatch spacing and substrate thickness. The equivalent-strain prediction shows similar directional
dependencies on laser power and scanning speed. In contrast, the sensitivity directions of von Mises
stress to these two parameters vary mainly across reference paths, and less frequently across
configurations. These contrasting sensitivities motivate a closer examination of how the process inputs
contribute to predictions through the thermal and mechanical pathways of PAIG-Net.

The mechanical pathway receives process and geometric information both directly and through
representations supplied by the thermal pathway. Its input attributions can therefore be separated
according to these computational routes. For von Mises stress, the five substrate and scanning-region
dimensions considered together contribute predominantly through the mechanical route, with the thermal
route accounting for approximately 2--40\% of their combined attribution magnitude, with median shares of
21\% at mid-scan and 10\% at the final stage, as shown in Supplementary Fig. S1. For laser power and
scanning speed, the thermal-route shares of stress-attribution magnitude are also generally lower at the
final stage than at mid-scan. These findings indicate that the relative allocation of input contributions
between the thermal and mechanical pathways is not fixed, but depends on the input descriptor and evolves
with the scanning stage.

To complement the attribution analysis, ALE curves are used to examine how the predicted responses vary
over the sampled parameter ranges, with the graph and query inputs regenerated consistently for each
parameter value. As shown in \namedref{Fig.}{fig:11}(a)--(b), the mean predicted temperature rise over the scan
area increases with laser power and decreases with scanning speed at both 20\% and 80\% of the simulated
duration. Increasing hatch spacing and substrate thickness also decreases the predicted temperature rise
over the evaluated ranges, as shown in \namedref{Fig.}{fig:11}(c)--(d). The absolute response changes are
larger at the later stage. However, when normalized by the mean predicted temperature rise at each stage,
the relative power-related change remains similar, whereas the relative speed-related change becomes
smaller, as shown in Supplementary Fig. S2. This distinction indicates that the increase in absolute
thermal response as scanning progresses does not necessarily correspond to a proportional increase in the
relative effect of each process parameter.

The ALE curves for the mean von Mises stress also show an increasing trend with laser power and a
decreasing trend with scanning speed at mid-scan, as shown in \namedref{Fig.}{fig:11}(e)--(f), and similar
decreasing trends can also be observed with increasing hatch spacing and substrate thickness, as shown in
\namedref{Fig.}{fig:11}(g)--(h). These relationships are qualitatively consistent with the corresponding
temperature-rise trends over the evaluated parameter ranges, although the attribution analysis shows that stress sensitivity directions vary mainly across reference paths. This distinction reflects the
complementary perspectives of the two analyses, as the attribution characterizes input contributions
relative to selected reference conditions, whereas ALE describes the predicted response trends across the
sampled parameter domain. Together, these results demonstrate that the input dependence of PAIG-Net
cannot be characterized by a single ranking or sensitivity direction, but varies with the predicted
physical quantity, process stage and computational pathway.

\FloatBarrier
\subsubsection{Encoding of physical states and process history}
\label{sec:4.3.2}

The attribution analysis above identifies how process and geometric inputs contribute to PAIG-Net
predictions, but does not reveal what physically meaningful information is organized within the hidden
representations. To investigate this, linear diagnostic readouts are fitted to recover selected physical
quantities from the node representations at different network locations, while the parameters of PAIG-Net
remain fixed. The readouts are evaluated on configurations excluded from their fitting. By restricting
the auxiliary mapping to a linear form, this analysis examines whether the selected physical quantities
are already accessible through weighted combinations of hidden features, rather than requiring a more
complex nonlinear model to reconstruct them. This analysis is particularly relevant to process history,
since PAIG-Net evaluates different query times without recurrent state updates.

For the thermal pathway, the selected quantities include the current temperature rise \(\theta\), the
maximum temperature rise reached up to the query time \(H_{\max}\), its excess over the current value
\(H_{\mathrm{ex}} = H_{\max} - \theta\), and the time integral of positive temperature rise \(D\). As
shown in \namedref{Table}{tab:3}, these quantities can be recovered from the learned thermal representations
through linear readouts. The brackets in \namedref{Table}{tab:3} indicate 95\% confidence intervals for the
readout \(R^{2}\) values. At the last fine-graph GMB, the readouts achieve \(R^{2}\)=0.987 for the
current temperature rise and approximately 0.91, 0.76 and 0.91 for \(H_{\max}\), \(H_{\mathrm{ex}}\) and
\(D\), respectively. These results indicate that PAIG-Net forms internal representations containing
linearly accessible information about both the current thermal state and the preceding heating history.

To further examine how this information is organized, the latent readouts are compared with models fitted
directly to the original inputs. The history-related quantities are recovered more accurately from the
learned thermal representations than from the linear input baselines, whose \(R^{2}\) values range from
0.48 to 0.66, as shown in \namedref{Table}{tab:3}. Small nonlinear models fitted to the inputs achieve
performance comparable to the latent readouts, indicating that the process and query descriptors contain
information relevant to the preceding thermal history. PAIG-Net organizes this information into internal
features from which the corresponding physical quantities can be recovered through a simple linear
mapping. To further examine whether the readouts preserve the correspondence between each configuration
and its thermal history, complete physical target trajectories are shuffled across configurations and the
readouts are refitted. At the last fine-graph GMB, the resulting \(R^{2}\) decreases from 0.762 to 0.188
for \(H_{\mathrm{ex}}\) and from 0.908 to 0.156 for \(D\), supporting the configuration-specific nature
of the recovered historical information, as shown in Supplementary Table S1.

The accessibility of the current thermal state and the evaluated history descriptors also changes as
scanning progresses, as shown in \namedref{Fig.}{fig:12}(a). The current temperature rise can already be
recovered with \(R^{2}\)=0.98 at 10\% of the simulated duration, whereas the history-related quantities
become more readily accessible at later stages. For example, the \(R^{2}\) of \(H_{\mathrm{ex}}\)
increases from 0.02 at 10\% to 0.74 at 50\%, while the readout performance for \(D\) exceeds
\(R^{2}\)=0.9 during the later stages. These differences indicate that the representations of the current
thermal state and preceding thermal exposure exhibit distinct patterns of accessibility throughout the
process.

\input{tables/table03}

\begin{figure}[htbp]
\centering
\includegraphics[width=\linewidth,height=0.72\textheight,keepaspectratio]{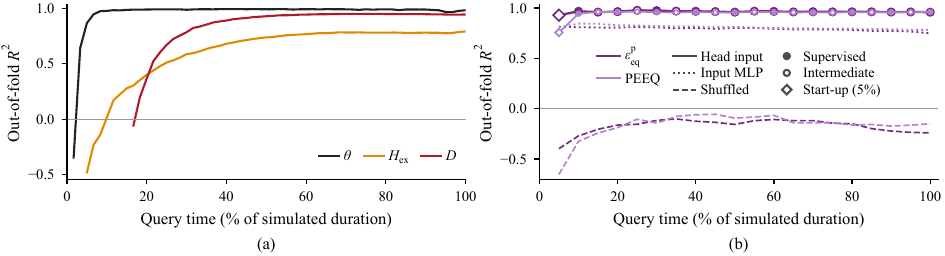}
\caption{Temporal evolution of physical-state readout performance: (a) thermal pathway, (b) mechanical pathway.}
\label{fig:12}
\end{figure}

\FloatBarrier
The same analysis is then applied to the mechanical pathway to examine where information about the
plastic state becomes accessible. In particular, accumulated equivalent plastic strain, PEEQ, is
considered as a history-related quantity that is not a direct prediction target of PAIG-Net. As shown in
\namedref{Table}{tab:3}, its readout \(R^{2}\) increases from 0.575 in the thermal representation supplied to
the mechanical pathway to 0.915 in the fused mechanical representation and 0.960 at the mechanical head
input. The equivalent magnitude of the plastic strain tensor exhibits a similar improvement. Both
quantities are also recovered more accurately from the fused and head-input representations than from the
nonlinear input baselines. These results indicate that the mechanical pathway further organizes
plastic-state information into representations from which it can be recovered more readily through linear
mappings. The complete readout results are provided in Supplementary Table S2.

To examine whether this organization extends beyond the time positions used for direct supervision, the
fitted readouts are further evaluated at intermediate query times. As shown in \namedref{Fig.}{fig:12}(b), the
PEEQ readout at the mechanical head input maintains \(R^{2}\) values close to 0.96 across most supervised
and intermediate stages. In contrast, disrupting the correspondence between configuration trajectories
and physical targets produces negative readout \(R^{2}\) values across the evaluated stages. Although the
readout performance is lower at the initial 5\% query time, accumulated plastic-state information remains
readily accessible as scanning progresses, including at time positions not directly used for supervision.

Together, these results demonstrate that PAIG-Net forms linearly accessible representations of thermal
history and accumulated plastic state without recurrent state updates. More generally, the differing
readout behaviors across network locations and process stages indicate that the accessibility of
physically meaningful information reflects its organization within the network, rather than a fixed
property of the physical quantity alone. With the recoverable physical information in PAIG-Net
representations identified, its functional role in the predictions can then be examined.

\FloatBarrier
\subsubsection{Functional roles across network locations and process stages}
\label{sec:4.3.3}

Although the readout analysis identifies physically meaningful information within PAIG-Net, its
accessibility does not establish whether the corresponding representations influence the predicted
fields. To examine their functional roles, the readout-associated directions are perturbed while the
external inputs and network parameters remain unchanged. By comparing the resulting predictions with
matched random controls, the analysis examines the model-internal causal effects of these representations
and how their influence depends on network location, predicted response and process stage.

\begin{figure}[htbp]
\centering
\includegraphics[width=\linewidth,height=0.72\textheight,keepaspectratio]{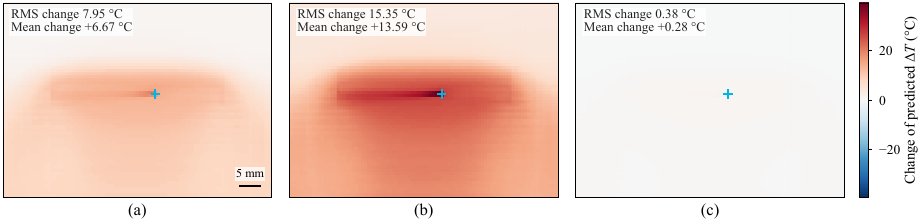}
\caption{Spatial responses to thermal interventions: (a) D-direction edit, (b) rescaled \(\theta\) response and (c) matched random edit.}
\label{fig:13}
\end{figure}

\begin{figure}[htbp]
\centering
\includegraphics[width=\linewidth,height=0.72\textheight,keepaspectratio]{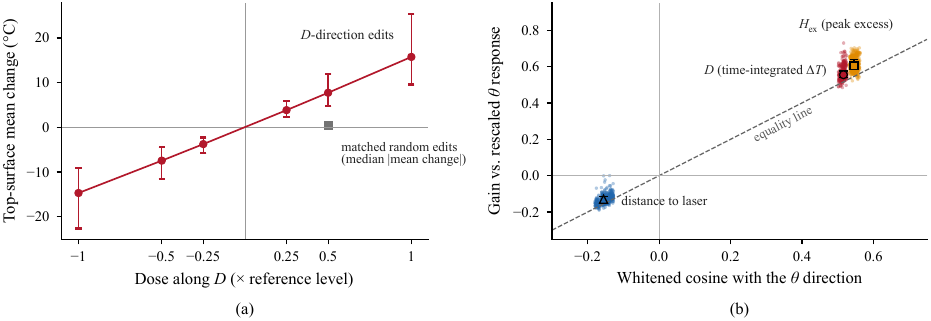}
\caption{Thermal intervention statistics: (a) dose response and (b) direction overlap and response gain.}
\label{fig:14}
\end{figure}

\begin{samepage}
The thermal representation is first examined through interventions along the direction associated with
accumulated positive thermal exposure, \(D\), at the last fine-graph GMB. As shown in
\namedref{Fig.}{fig:13}(a) and (c), the intervention produces a structured temperature response around the
heated region, whereas the matched random edit produces a much smaller effect. The temperature response
also varies monotonically with intervention dose and is approximately antisymmetric between positive and
negative edits, as shown in \namedref{Fig.}{fig:14}(a). At the +0.5 dose, the median ratio of the all-node RMS
responses to those of matched random edits is approximately 16 across the evaluated configurations. These
results demonstrate that the history-associated direction is not merely linearly accessible, but also has
a clear model-internal causal effect on downstream temperature predictions.

\end{samepage}

\input{tables/table04}

\input{tables/table05}

\begin{figure}[htbp]
\centering
\includegraphics[width=.72\linewidth]{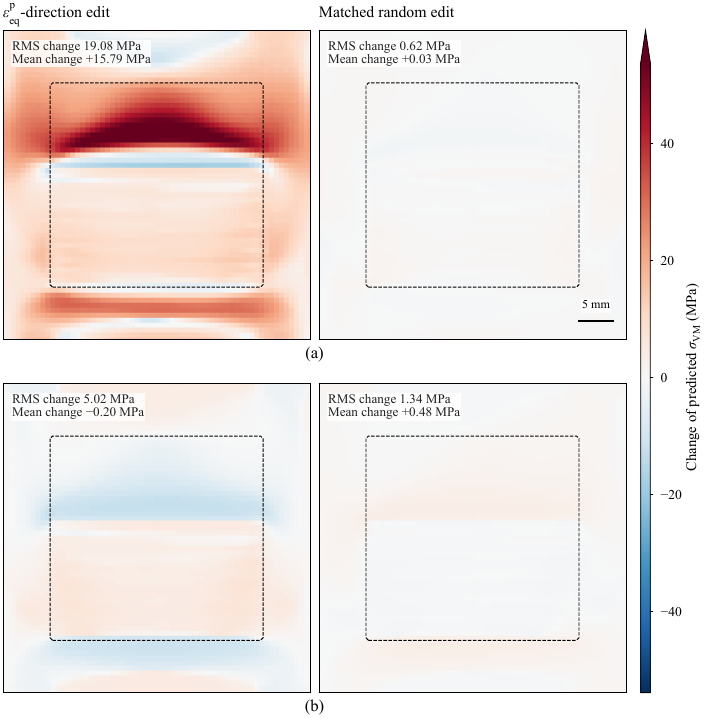}
\caption{Spatial responses to mechanical interventions and matched random edits: (a) fused representation and (b) head input.}
\label{fig:15}
\end{figure}

However, the origin of this functional effect remains unclear, as it may arise from information specific
to thermal history or from components shared with the current thermal state. To investigate this, the
response along the current-temperature direction, \(\theta\), is linearly rescaled to the perturbation
length of the \(D\) edit, as shown in \namedref{Fig.}{fig:13}(b). The unedited field and nodal response
comparison for this example are provided in Supplementary Fig. S3. Across the evaluated scanning records, the two
temperature-response fields have a median spatial cosine similarity of 0.996. Furthermore, the relative
response gain closely follows the overlap with the \(\theta\) readout direction, as shown in
\namedref{Fig.}{fig:14}(b), with similar behavior observed for the peak-excess direction, \(H_{\mathrm{ex}}\).
These results indicate that, at the examined network location, the functional effects of the
history-associated directions are largely explained by components shared with the current-temperature
representation. On this basis, the proposed physics audit distinguishes the accessibility of physical
information from the specific components through which it influences predictions.

\FloatBarrier
Having examined the functional effects of thermal-history information, the analysis next investigates how
physically associated representations contribute to the mechanical predictions at different network
locations. For this purpose, interventions are performed along the readout directions associated with
elastic deviatoric strain, plastic-strain magnitude, accumulated plastic strain and thermal history, at
both the fused mechanical representation and the prediction-head input. At the fused representation,
these interventions produce clear changes in the predicted von Mises stress, including those associated
with PEEQ and \(H_{\mathrm{ex}}\), which are not direct prediction targets. Interestingly, some
directions with substantially different orientations in the latent space produce similar stress
responses. This indicates that the geometric similarity of physical readout directions does not
necessarily determine their functional similarity.

The functional effects become more differentiated near the prediction heads. \namedref{Table}{tab:4} reports
median changes in scan-area mean predictions. The upper block gives signed von Mises stress changes and
absolute changes for matched random edits in MPa, while the lower block gives relative changes in
percent. As shown in \namedref{Table}{tab:4}, interventions along the plastic-history-associated directions
produce weaker VM stress responses at the head input than at the fused representation, while retaining
pronounced effects on the strain predictions. The spatial responses in \namedref{Fig.}{fig:15} further
illustrate this difference, with the same type of physical information exerting different effects
depending on where it is modified. These results indicate that physically associated representations do
not serve fixed functions throughout the mechanical network. Instead, their effects depend on both the
network location and the predicted physical response.

The functional differentiation described above also evolves as the scanning process progresses.
\namedref{Table}{tab:5} reports median slopes of the scan-area mean von Mises stress response in MPa per
standard deviation of the intervention target. As shown in \namedref{Table}{tab:5}, interventions along the
plastic-history-associated directions produce increasingly pronounced von Mises stress responses at the
prediction-head input, whereas their responses at the fused representation vary non-monotonically and are
lower at 85\% than at 50\%. Furthermore, the late-stage change at the head input is already evident at
the supervised 80\% stage, rather than emerging only at the unsupervised 85\% query. These results reveal
a stage-dependent organization of physically associated information within PAIG-Net, where its causal
effects on downstream predictions depend on network location, predicted response and process stage.
Further mechanical intervention results and confidence intervals are provided in Supplementary Figs.
S4--S5 and Supplementary Tables S3--S5.

\FloatBarrier
\subsubsection{Physical representations in process-induced responses}
\label{sec:4.3.4}

Based on the intervention analysis above, this work further examines whether the identified physical
representations contribute to the model response when the process conditions change. To this end,
selected representations are exchanged between paired process configurations while the external inputs of
the receiving configuration remain unchanged, allowing the causal effects of these exchanges on response
transmission and blocking to be examined.

\begin{figure}[htbp]
\centering
\makebox[\linewidth][c]{\includegraphics[width=157.3mm]{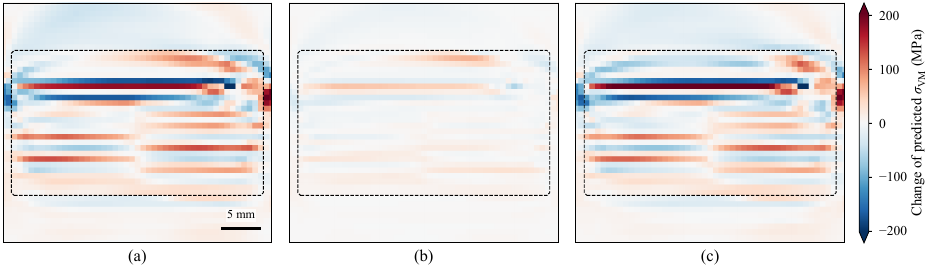}}
\caption{Von Mises stress responses to a prescribed process change in an illustrative pair: (a) model response; (b) scalar-subspace transfer; (c) elastic-strain-tensor transfer.}
\label{fig:16}
\end{figure}

The predicted responses to the prescribed process changes are first compared with the corresponding FE
responses. The median spatial cosine similarities reach 0.993, 0.95 and 0.77 for temperature rise,
equivalent strain and von Mises stress, respectively, indicating good agreement in the thermal and strain
response patterns, with relatively weaker agreement for stress. To identify which part of the thermal
representation transmits the thermal response, the complete output of the last fine-level GMB is compared
with the subspaces defined by its physical readouts. Exchanging the complete block output produces a
median aligned transfer coefficient of 0.73. Exchanging only the direction associated with the current
temperature rise, \(\theta\), gives transfer and blocking coefficients of 0.93 and 0.95, respectively.
Expanding the exchanged subspace to include the peak-excess and accumulated thermal-exposure directions,
\(H_{\mathrm{ex}}\) and \(D\), gives corresponding coefficients of 0.91 and 0.93, without further
improving response transmission. Detailed results are provided in Supplementary Table S6.

Together with the results in \namedref{Sections}{sec:4.3.2} and \manuscriptref{sec:4.3.3}{\ref*{sec:4.3.3}}, these findings provide a more
complete understanding of how PAIG-Net represents and uses thermal-history information. The network forms
linearly recoverable representations of thermal history, while controlled interventions along the
associated directions demonstrate their causal effects on downstream temperature predictions. Together,
the intervention and exchange results indicate that these effects are largely explained by components
shared with the current-temperature representation at the examined network location. Therefore, the
proposed physics audit not only identifies the physical information encoded within the network, but also
distinguishes its accessibility from the functional contributions through which it influences
predictions.

Having examined the thermal response, the physics audit further investigates how the mechanical
representation transmits the process-induced von Mises stress response. Although von Mises stress is a
scalar output, its calculation depends on the underlying elastic-strain tensor. This raises the question
of whether the corresponding model response is transmitted primarily through scalar physical descriptors
or through tensor-associated representations. Exchanging the two scalar directions associated with the
deviatoric elastic-strain and plastic-strain magnitudes produces a median transfer coefficient of only
0.18, while the von Mises readout direction gives 0.19. In contrast, the six-dimensional elastic-strain
tensor subspace yields transfer and blocking coefficients of 0.93 and 0.94, respectively, substantially
exceeding the effects of matched random subspaces. Detailed results are provided in Supplementary Table
S6.

This difference is also reflected in the spatial responses shown in \namedref{Fig.}{fig:16}(a)--(c), where the
tensor-associated exchange reproduces the original model stress response more closely than the scalar
exchange. These findings indicate that the process-induced stress response in PAIG-Net is largely
transmitted through tensor-associated information rather than the tested scalar magnitude directions.
More importantly, by causally examining the effects of exchanging physically identified internal
representations, the proposed physics audit reveals how the underlying physical structure of a predicted
quantity is reflected in the network response transmission, rather than relying on the dimensionality of
the predicted output alone. Additional response maps for this example are provided in Supplementary Fig.
S7.

Based on tensor-associated transmission of the stress response, the proposed physics audit can further
analyze how the thermal and mechanical pathways contribute to the model responses under changing process
conditions. To investigate this, the thermal-pathway inputs and mechanical-encoder representations are
exchanged separately between paired process configurations. The two pathways yield comparable transfer
coefficients for equivalent strain, 0.45 and 0.46, respectively, whereas the VM stress response is
transmitted predominantly through the mechanical encoding, with corresponding coefficients of 0.12 and
0.89. Furthermore, the thermal-pathway coefficient for VM decreases from 0.35 at 5\% of the simulated
duration to 0.06 at the final stage. Detailed results are provided in Supplementary Table S6 and
Supplementary Fig. S6.

These results reveal that PAIG-Net does not rely on a fixed allocation of predictive information between
its thermal and mechanical pathways. Instead, this allocation varies with the predicted response and
process stage. Since the mechanical encoder also receives process and scanning information, thermally
related information can be represented within the mechanical pathway rather than passing exclusively
through the predicted-temperature pathway. The representation-exchange analysis therefore reveals how the
network organizes its internal computational pathways, providing insights that cannot be obtained from
prediction accuracy alone.

Taken together, these analyses demonstrate how the proposed physics audit progressively examines the
physical information learned and used by PAIG-Net, from input dependence and physical-state encoding to
functional effects and response transmission. The distinction between accessible thermal-history
representations and their functional contributions, together with the tensor-associated transmission of
stress responses and the stage-dependent allocation of computational pathways, reveals aspects of the
network that prediction accuracy alone cannot establish. While these findings characterize PAIG-Net, the
combination of input attribution, physical-state readouts, internal interventions and representation
exchanges provides a reusable approach for investigating how other GNN-based physical surrogates organize
and utilize physical information.

\FloatBarrier
\section{Conclusion}
\label{sec:5}

In this work, PAIG-Net is developed as a physics-structured graph neural surrogate for spatiotemporal
thermomechanical field prediction in LPBF-related laser scanning. The network combines multiscale graph
processing, time-dependent conditioning, thermal--mechanical coupling and deterministic constitutive
closure to predict temperature rise, strain and stress fields under prescribed process and geometric
conditions. The case study on bare 304 stainless steel substrates demonstrates high predictive accuracy
across different configurations and process stages, including intermediate times not directly supervised
during training. Its time-conditioned formulation supports efficient field evaluation at arbitrary query
times.

Beyond predictive accuracy, the physics audit distinguishes the accessibility of physical information
within PAIG-Net from its functional contribution to prediction. Thermal-history and accumulated
plastic-state information is linearly accessible without recurrent updates, while the thermal
intervention and exchange results show that the examined history-associated effects largely reflect
components shared with the current thermal state. The mechanical analyses reveal that the roles of
physical representations depend on network location, predicted response and process stage, rather than
being fixed properties of the physical descriptors alone. Representation exchanges further show that the
process-induced von Mises stress response is transmitted more effectively through elastic-strain
tensor-associated subspaces than through the tested scalar descriptors. The relative contributions of the
thermal and mechanical pathways also change with the predicted response and process stage.

The proposed physics audit uses solver-derived physical states and controlled process comparisons to
relate learned representations to their model-internal effects. It provides a reusable approach for
investigating how physical information is organized and used within GNN-based surrogates, extending their
evaluation beyond predictive accuracy and input attribution. By connecting coordinated field prediction
with physically grounded investigation of internal computation, this work provides a basis for developing
and evaluating more transparent and interpretable neural surrogates for smart manufacturing.

%% file: tables/table01.tex
\begin{table}[htbp]
\centering
\caption{Nominal process and geometric parameter ranges for the laser scanning study}
\label{tab:1}
\fontsize{9.5}{12}\selectfont
\setlength{\tabcolsep}{0pt}
\renewcommand{\arraystretch}{1.18}
\begin{tabular}{@{}>{\centering\arraybackslash}m{.323\linewidth}>{\centering\arraybackslash}m{.293\linewidth}>{\centering\arraybackslash}m{.298\linewidth}@{}}
\toprule[1pt]
Parameter & Nominal Reference-scale range & Nominal Simulation-scale range \\
\midrule[.48pt]
Laser power, $P$ (W) & $P_{\mathrm{ref}} = \text{100--300}$ & $P_{\mathrm{sim}} = \text{125--375}$ \\
Scanning speed, $v$ (mm/s) & $v_{\mathrm{ref}} = \text{300--2000}$ & $v_{\mathrm{sim}} = \text{30--200}$ \\
Target hatch spacing, $h_{\mathrm{target}}$ (mm) & $h_{\mathrm{ref}} = \text{0.06--0.10}$ & $h_{\mathrm{sim,target}} = \text{0.75--1.25}$ \\
Substrate length, $L_{\mathrm{sub}}$ (mm) & $L_{\mathrm{sub}} = \text{30--60}$ & $L_{\mathrm{sub}} = \text{30--60}$ \\
Substrate width, $W_{\mathrm{sub}}$ (mm) & $W_{\mathrm{sub}} = \text{30--60}$ & $W_{\mathrm{sub}} = \text{30--60}$ \\
Substrate thickness, $t_{\mathrm{sub}}$ (mm) & $t_{\mathrm{sub}} = \text{0.3--1.5}$ & $t_{\mathrm{sub}} = \text{0.3--1.5}$ \\
Scan-length ratio, $r_{L}$ & $r_{L} = \text{0.6--0.9}$ & $r_{L} = \text{0.6--0.9}$ \\
Scan-width ratio, $r_{W}$ & $r_{W} = \text{0.6--0.9}$ & $r_{W} = \text{0.6--0.9}$ \\
\bottomrule[1pt]
\end{tabular}
\end{table}

%% file: tables/table02.tex
\begin{table}[htbp]
\centering
\caption{Accuracy on the test configurations. Bracketed values indicate 95\% bootstrap confidence intervals for median WAPE.}
\label{tab:2}
\fontsize{9.5}{12}\selectfont
\setlength{\tabcolsep}{0pt}
\renewcommand{\arraystretch}{1.18}
\begingroup
\newcolumntype{Z}[1]{>{\centering\arraybackslash}m{#1}}
\begin{tabular}{@{}Z{.105\linewidth}Z{.117\linewidth}Z{.163\linewidth}Z{.163\linewidth}Z{.088\linewidth}Z{.100\linewidth}Z{.132\linewidth}Z{.132\linewidth}@{}}
\toprule[1pt]
 & & \multicolumn{2}{c}{WAPE (\%)} & \multicolumn{2}{c}{$R^2$} & \multicolumn{2}{c}{MAE} \\
\cmidrule[.35pt]{3-8}
Response & Stage & All & Nominal & All & Nominal & All & Nominal \\
\midrule[.55pt]
\multirow{2}{=}{\centering $\Delta T$} & Final stage & 1.12~[1.07, 1.18] & 1.01~[0.94, 1.08] & 0.9994 & 0.9995 & 1.64\,\ensuremath{{}^{\circ}\mathrm{C}} & 1.53\,\ensuremath{{}^{\circ}\mathrm{C}} \\
 & All stages & 1.86~[1.76, 1.91] & 1.69~[1.57, 1.82] & 0.9979 & 0.9983 & 2.01\,\ensuremath{{}^{\circ}\mathrm{C}} & 1.83\,\ensuremath{{}^{\circ}\mathrm{C}} \\
\multirow{2}{=}{\centering $\varepsilon_{\mathrm{eq}}$} & Final stage & 5.94~[5.53, 6.44] & 4.86~[4.42, 5.23] & 0.9487 & 0.9938 & $3.25\times 10^{-4}$ & $1.88\times 10^{-4}$ \\
 & All stages & 6.26~[6.02, 6.67] & 5.33~[5.02, 5.98] & 0.9681 & 0.9952 & $1.86\times 10^{-4}$ & $1.19\times 10^{-4}$ \\
\multirow{2}{=}{\centering $\sigma_{\mathrm{VM}}$} & Final stage & 9.30~[9.03, 9.79] & 8.30~[7.53, 9.25] & 0.9390 & 0.9681 & 9.57\,MPa & 7.66\,MPa \\
 & All stages & 9.10~[8.83, 9.59] & 8.70~[8.10, 9.06] & 0.9474 & 0.9643 & 7.89\,MPa & 6.62\,MPa \\
\bottomrule[1pt]
\end{tabular}
\endgroup
\end{table}

%% file: tables/table03.tex
\begin{table}[htbp]
\centering
\caption{Linear readout of physical states at different network locations.}
\label{tab:3}
\fontsize{9.5}{12.6}\selectfont
\setlength{\tabcolsep}{0pt}
\renewcommand{\arraystretch}{1.17}
\setlength{\aboverulesep}{0pt}
\setlength{\belowrulesep}{0pt}
\begin{tabular}{@{}w{c}{0.17607\linewidth}w{c}{0.16659\linewidth}w{c}{0.16057\linewidth}w{c}{0.02658\linewidth}w{c}{0.16035\linewidth}w{c}{0.15745\linewidth}w{c}{0.15239\linewidth}@{}}
\toprule[1.15pt]
\multicolumn{3}{c}{Input models} & & \multicolumn{3}{c}{Network locations} \\
\cmidrule[0.55pt]{1-3}\cmidrule[0.55pt]{5-7}
Quantity & Linear & MLP &  & Encoder & GMB 8 & Head \\
\cmidrule[0.65pt]{1-3}\cmidrule[0.65pt]{5-7}
\multirow[c]{2}{*}{$\theta$} & 0.639 & 0.951 &  & 0.501 & 0.987 & 0.995 \\
 & [0.612, 0.661] & [0.942, 0.958] &  & [0.460, 0.541] & [0.986, 0.989] & [0.994, 0.996] \\
\multirow[c]{2}{*}{$H_{\max}$} & 0.655 & 0.919 &  & 0.529 & 0.913 & 0.904 \\
 & [0.616, 0.682] & [0.912, 0.926] &  & [0.476, 0.573] & [0.907, 0.920] & [0.895, 0.913] \\
\multirow[c]{2}{*}{$H_{\mathrm{ex}}$} & 0.480 & 0.782 &  & 0.431 & 0.762 & 0.731 \\
 & [0.440, 0.521] & [0.765, 0.797] &  & [0.380, 0.483] & [0.736, 0.781] & [0.705, 0.750] \\
\multirow[c]{2}{*}{$D$} & 0.504 & 0.951 &  & 0.396 & 0.908 & 0.831 \\
 & [0.421, 0.586] & [0.931, 0.976] &  & [0.317, 0.493] & [0.876, 0.942] & [0.773, 0.891] \\
\midrule[1pt]
Quantity & Linear & MLP &  & Thermal input & Fused & Head \\
\cmidrule[0.65pt]{1-3}\cmidrule[0.65pt]{5-7}
\multirow[c]{2}{*}{$\varepsilon_{\mathrm{eq}}^{p}$} & 0.536 & 0.796 &  & 0.647 & 0.936 & 0.965 \\
 & [0.429, 0.736] & [0.727, 0.921] &  & [0.548, 0.811] & [0.911, 0.977] & [0.951, 0.989] \\
\multirow[c]{2}{*}{PEEQ} & 0.381 & 0.806 &  & 0.575 & 0.915 & 0.960 \\
 & [0.307, 0.581] & [0.747, 0.937] &  & [0.525, 0.683] & [0.899, 0.957] & [0.940, 0.966] \\
\multirow[c]{2}{*}{$\sigma_{\mathrm{VM}}$} & 0.379 & 0.649 &  & 0.527 & 0.835 & 0.852 \\
 & [0.346, 0.413] & [0.613, 0.681] &  & [0.507, 0.543] & [0.816, 0.852] & [0.737, 0.916] \\
\bottomrule[1.15pt]
\end{tabular}
\end{table}

%% file: tables/table04.tex
\begin{table}[htbp]
\centering
\caption{Mechanical intervention effects across network locations and predicted responses.}
\label{tab:4}
\fontsize{10}{12}\selectfont
\setlength{\tabcolsep}{0pt}
\setlength{\arrayrulewidth}{0.55pt}
\setlength{\aboverulesep}{0pt}
\setlength{\belowrulesep}{0pt}
\renewcommand{\arraystretch}{1.23}
\begin{tabular}{@{}
  >{\centering\arraybackslash}m{.1605\linewidth}
  >{\centering\arraybackslash}m{.2078\linewidth}
  >{\centering\arraybackslash}m{.1942\linewidth}
  m{.0354\linewidth}
  >{\centering\arraybackslash}m{.2078\linewidth}
  >{\centering\arraybackslash}m{.1942\linewidth}@{}}
\toprule[1.1pt]
 & \multicolumn{2}{c}{Fused representation} & & \multicolumn{2}{c}{Head input} \\
\cline{2-3}\cline{5-6}
Direction & Edit (signed) & Matched\par random $\lvert\Delta\rvert$
          & & Edit (signed) & Matched\par random $\lvert\Delta\rvert$ \\
\cline{1-3}\cline{5-6}
$\varepsilon_{\mathrm{eq}}^{p}$ & 11.06 & 0.47 & & 1.27 & 0.41 \\
PEEQ                            &  9.42 & 0.60 & & 0.46 & 0.43 \\
$H_{\mathrm{ex}}$               &  8.96 & 0.67 & & 1.92 & 0.48 \\
\cline{1-3}\cline{5-6}
Direction & $\sigma_{\mathrm{VM}}$ & $\varepsilon_{\mathrm{eq}}$
          & & $\sigma_{\mathrm{VM}}$ & $\varepsilon_{\mathrm{eq}}$ \\
\cline{1-3}\cline{5-6}
$\varepsilon_{\mathrm{eq}}^{p}$ & 12.7 & 44.2 & & 2.2 & 53.4 \\
PEEQ                            & 10.5 & 40.3 & & 1.0 & 51.7 \\
$H_{\mathrm{ex}}$               & 11.0 & 42.5 & & 3.1 & 53.2 \\
\bottomrule[1.1pt]
\end{tabular}
\end{table}

%% file: tables/table05.tex
\begin{table}[htbp]
\centering
\caption{Process-stage dependence of mechanical intervention effects on von Mises stress.}
\label{tab:5}
\fontsize{10}{12}\selectfont
\setlength{\tabcolsep}{0pt}
\setlength{\arrayrulewidth}{0.55pt}
\setlength{\aboverulesep}{0pt}
\setlength{\belowrulesep}{0pt}
\renewcommand{\arraystretch}{1.23}
\begin{tabular}{@{}
  >{\centering\arraybackslash}m{.2088\linewidth}
  >{\centering\arraybackslash}m{.1244\linewidth}
  *{2}{>{\centering\arraybackslash}m{.1242\linewidth}}
  m{.0288\linewidth}
  >{\centering\arraybackslash}m{.1412\linewidth}
  *{2}{>{\centering\arraybackslash}m{.1242\linewidth}}@{}}
\toprule[1.1pt]
 & \multicolumn{3}{c}{Fused representation} & & \multicolumn{3}{c}{Head input} \\
\cline{2-4}\cline{6-8}
Direction & 50\% & 80\% & 85\% & & 50\% & 80\% & 85\% \\
\cline{1-4}\cline{6-8}
$\varepsilon_{\mathrm{eq}}^{p}$ & 23.0 & 16.6 & 17.7 & & 3.1 & 7.4 & 9.3 \\
PEEQ                            & 19.6 & 13.8 & 14.0 & & 1.3 & 5.5 & 7.3 \\
\bottomrule[1.1pt]
\end{tabular}
\end{table}

%% file: backmatter.tex
\section*{CRediT authorship contribution statement}

\textbf{Chang Sun}: Writing -- original draft, Visualization, Validation, Software, Methodology,
Investigation, Formal analysis, Conceptualization. \textbf{Hou Yi Chia}: Writing -- original draft,
Validation, Software. \textbf{Daijun Hu}: Investigation, Data curation. \textbf{Wentao Yan}: Writing --
review \& editing, Supervision, Resources, Funding acquisition, Conceptualization, Project administration

\section*{Declaration of Competing Interest}

The authors declare that they have no known competing financial interests or personal relationships that
could have appeared to influence the work reported in this paper.

\section*{Acknowledgments}

Wentao Yan acknowledges the funding support by A*STAR under its Individual Research Project (M24N7c0082)
and Science and Technology Project of Jiangsu Province (grant number: BZ2022056). Chang Sun acknowledges
the financial support from the NUS Presidential Graduate Fellowship from National University of
Singapore.

\section*{Appendix A. Supplementary data}

Supplementary data to this work can be found in the separate supplementary material file.

\section*{Data availability}

The code and data supporting the findings of this work are publicly available at:
\url{https://github.com/ChangSun-Eng/PAIG-Net}